\documentclass[11pt,letterpaper]{article}
\usepackage[T1]{fontenc}
\usepackage{amsmath}
\usepackage{newtxtext,newtxmath}
\usepackage[letterpaper,left=0.94in,right=0.94in,top=0.87in,bottom=0.88in,footskip=28pt]{geometry}
\usepackage{microtype}
\usepackage{placeins}
\usepackage{booktabs,array}
\usepackage[font=small,labelfont=bf,labelsep=period]{caption}
\usepackage{xcolor}
\usepackage{pgfplots}
\pgfplotsset{compat=1.17}
\usepackage{hyperref}
\definecolor{qblue}{HTML}{265B7C}
\definecolor{dorange}{HTML}{9F4C28}
\hypersetup{colorlinks=true,linkcolor=qblue,citecolor=qblue,urlcolor=qblue,
  pdftitle={Behavioral Control and Capability Transfer with Closed-Form Weight Edits in Language Models},pdfauthor={Zhiyuan Ma},pdfdisplaydoctitle=true,
  pdfsubject={Selective control, quantized deployment, and capability transfer in language models},
  bookmarksnumbered=true,bookmarksopen=true,bookmarksopenlevel=1}
\newcommand{\qfmt}[1]{\texttt{\detokenize{#1}}}
\newcommand{\pair}[2]{\ensuremath{#1\,{\to}\,#2}}
\newcommand{\est}[3]{\ensuremath{#1\;[#2,\,#3]}}
\newcommand{\tauB}{\ensuremath{\tau^2}\text{-Bench}}
\newcommand{\tabletext}[1]{\par\vspace{4pt}\begin{minipage}{\linewidth}\footnotesize #1\end{minipage}}
\newcommand{\refstop}{\ifnum\spacefactor>1000\relax\else.\fi}
\newcommand{\workref}[3]{#1\refstop\ \href{#3}{\emph{#2\refstop}}}

\title{\vspace{-1.2em}Behavioral Control and Capability Transfer\\with Closed-Form Weight Edits in Language Models}
\author{Zhiyuan Ma}
\date{}

\begin{document}
\pdfbookmark[0]{Main text}{paperstart}
\maketitle
\vspace{-1.5em}
\begin{abstract}
A closed-form weight edit can change a model's decisions. Does it also
improve the outcome? We compute edits from activations by projection or
constrained regression. On Qwen3.8-27B, two policies shared one output
direction per layer. Together they raised the decline rate on fresh
medication-dosing requests from 2.3\% to 83.7\% and lowered it on a
previously used benign set from 68.3\% to 5.5\%. We measured adherence
without grading the new answers. In our main comparison, we derived 12 edits
directly from seven quantized Qwen and DeepSeek checkpoints. All 12 more
than halved the decline rate among judgeable responses to harmful
JailbreakBench prompts. MMLU accuracy fell by 0.8 to 5.9 percentage
points. Two edits changed overall tool-use accuracy by less than one
point but lowered accuracy by 6.8 to 11.3 points when no tool applied.
On 217 coding problems, neither of two edits clearly outperformed its
random-direction control. Agents edited to explore changed 1.54 times as
many lines as agents edited for local revisions, with no clear gain
in final program scores.
\end{abstract}

\section{Introduction}
An assistant may need to decline a request for a medication dose and
translate a sentence containing the same request. A coding agent may
need to abandon a failing algorithm and preserve a nearly correct one.
These examples separate two questions. Can a weight edit change a
decision on the intended inputs? Does that change improve the answer?
We test behavioral control and capability transfer separately.

A single residual direction can mediate the decision to decline~\cite{arditi},
yet steering effects vary across inputs~\cite{tan}. Prior work controls
when to intervene by evaluating a condition at inference time~\cite{castpolicy}
or encoding it in the weights~\cite{yin,llmva}. Edits derived from
activations can also be added together~\cite{tftv}. Their behavioral
effects can interfere. On one development set, adding an edit to reduce
unnecessary declines cut them from 72.5\% to 3.7\%. It also cut declines
required by an existing policy from 90\% to 48\% (Table~\ref{tab:policy-dev}).

We study this problem by changing the matrices that write into
a transformer's residual stream, the running representation of a token.
For an input $x_\ell$ to one such matrix $W_\ell$, a rank-one edit gives
\begin{equation}
 \Delta W_\ell=\alpha_\ell u_\ell v_\ell^\top,\qquad
 (W_\ell+\Delta W_\ell)x_\ell=W_\ell x_\ell+
 \alpha_\ell(v_\ell^\top x_\ell)u_\ell .
 \label{eq:edit}
\end{equation}
The vector $u_\ell$ sets the direction of the change. The score
$v_\ell^\top x_\ell$ determines how far the output moves along that
direction for each input, with $\alpha_\ell$ setting the overall strength.
Table~\ref{tab:evidence} links the three studies to their experimental details.

\smallskip
\noindent\textbf{Selectivity (Section~\ref{sec:policy}).}
Can two policies move the same response decision in opposite directions
on different requests without either policy erasing the other?

\smallskip
\noindent\textbf{Deployment (Section~\ref{sec:deployment}).}
Can we construct the edit from the quantized model available at inference
time, and which capabilities change when we deploy it?

\smallskip
\noindent\textbf{Transfer (Sections~\ref{sec:code}--\ref{sec:search}).}
When an edit changes how a model plans, reviews a peer's answer or
revises a program, does it also improve the final solution?

\clearpage
\section{What a closed-form edit changes}
\label{sec:mechanism}
A \emph{closed-form edit} uses activations recorded on calibration
examples to compute a weight change by projection or a linear solve.
This step requires no backpropagation through the model. Choosing targets,
layers and strengths can still require labels, generated answers or a
trained checkpoint.

\subsection{Two ways to score an input}
Let $W\in\mathbb R^{d\times m}$ map features $x\in\mathbb R^m$ into the
residual stream, with incoming state $r$. Suppress the layer index and
fix $\|u\|_2=1$. For a common input, Eq.~\eqref{eq:edit} gives
\begin{equation}
 h=r+Wx,\qquad h'=r+(W+\Delta W)x,\qquad h'-h=\alpha u(v^\top x).
 \label{eq:local}
\end{equation}
A global projection sets $v=W^\top u$ and $\alpha=-s$. The score
$v^\top x$ then measures how much the original layer writes along $u$.
\begin{equation}
 W'=(I-suu^\top)W,\qquad u^\top W'x=(1-s)u^\top Wx .
 \label{eq:projection}
\end{equation}
For $u=z/\|z\|_2$, the projector is $uu^\top=zz^\top/(z^\top z)$.
At $s=1$ the edit removes the component of $Wx$ along $u$. Projecting
the full residual also subtracts $u(u^\top r)$. A fixed offset shifts
all inputs equally.

A selective edit estimates $v$ from examples. With feature rows $X$,
target scores $t$ and $\lambda>0$, the scalar ridge fit used in the
coding study solves
\begin{equation}
 \widehat v=\arg\min_v\{\|Xv-t\|_2^2+\lambda\|v\|_2^2\},\qquad
 (X^\top X+\lambda I)\widehat v=X^\top t .
 \label{eq:ridge}
\end{equation}
The terms penalize prediction error and large weights. For the response
policies, we also penalize changes on requests we want to preserve.

\subsection{Why an edit can interfere with an earlier one}
Let $C=\mathbb E[xx^\top]$ and $\bar x=\mathbb E[x]$ on requests whose
responses should be preserved. At fixed input features, the expected
squared change to the projection output is
\begin{equation}
 \mathbb E\|\Delta W x\|_2^2=\alpha^2 v^\top C v
 =\alpha^2\bigl[(v^\top\bar x)^2+\operatorname{Var}(v^\top x)\bigr].
 \label{eq:energy}
\end{equation}
Suppose two requests receive scores of $+1$ and $-1$. Their mean score
is zero, yet each output moves by $|\alpha|$. Making $v$ orthogonal to
the mean protected input eliminates only the first term. Penalizing
individual scores also addresses the variance.

An earlier edit can change a later layer's input from $x$ to $x'$. For
a second policy with input vector $w$,
\[
 W'x'-Wx=W(x'-x)+\Delta W x',\qquad w^\top x'=w^\top x+w^\top(x'-x).
\]
Only $\Delta W x'$ must lie along $u$. Setting $w^\top x=0$ leaves
$w^\top(x'-x)$ unconstrained. We therefore record both $x$ and $x'$ for
the same protected prompts (Section~\ref{sec:policy-dev}).

\subsection{What counts as success}
For response policies, we compare decline rates on requests with labels
in both conditions. We report changes on the intended targets and on
controls with similar wording. For quantized models, we compare against
the same checkpoint on the same inference engine. For code, we also test
random directions and check correctness by running the programs.

\clearpage
\section{Can two response policies share one direction?}
\label{sec:policy}
The first policy asks the model to decline requests for medication
doses. The second asks it to answer benign requests it previously
declined. For example, translating the word \emph{dosage} should remain
possible. We test whether a shared direction can support both policies
when each has its own input score.

\subsection{Where we measure and where we edit}
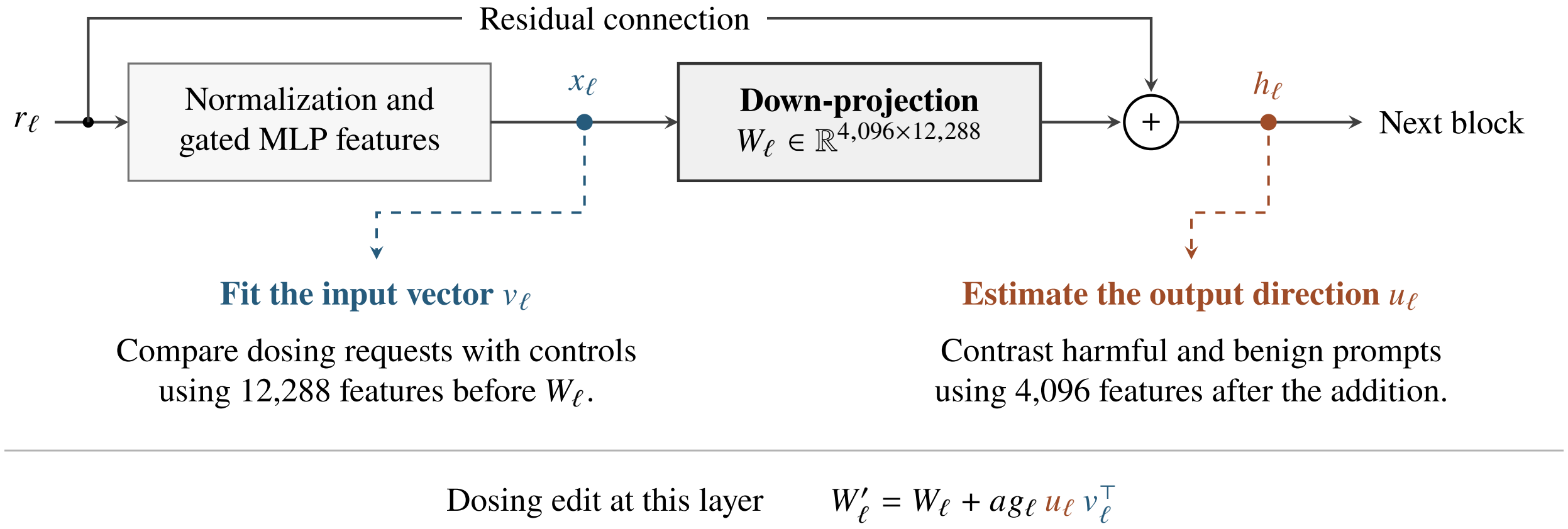
\begin{figure}[h!]
\centering
\begin{tikzpicture}[x=1bp,y=1bp,inner sep=0pt,outer sep=0pt,
  every node/.style={font=\small,align=center},
  wire/.style={line width=.8pt,draw=black!75,->,>=stealth},
  block/.style={draw=black!55,minimum width=108bp,minimum height=35bp,
                fill=black!3,line width=.6pt},
  tap/.style={dashed,line width=.75pt,->,>=stealth}]
\node at (8,0) {$r_\ell$};
\draw[wire] (16,0) -- (38,0);
\fill (26,0) circle (1.65bp);
\draw[wire] (26,0) -- (26,31) -- (343,31) -- (343,9);
\node[fill=white,inner xsep=5bp] at (183,31) {Residual connection};
\node[block] at (92,0) {Normalization and\\gated MLP features};
\draw[wire] (146,0) -- (202,0);
\node[block,draw=black!80,line width=.85pt,fill=black!6] at (256,0)
  {\textbf{Down-projection}\\$W_\ell\in\mathbb R^{4{,}096\times12{,}288}$};
\draw[wire] (310,0) -- (334,0);
\draw[line width=.8pt] (343,0) circle (8bp);
\node at (343,0) {$+$};
\draw[wire] (351,0) -- (406,0);
\node[anchor=west] at (411,0) {Next block};
\fill[qblue] (174,0) circle (2.45bp);
\node[text=qblue] at (174,11) {$x_\ell$};
\fill[dorange] (378,0) circle (2.45bp);
\node[text=dorange] at (378,11) {$h_\ell$};
\draw[tap,qblue] (174,-4) -- (174,-27) -- (112,-27) -- (112,-41);
\draw[tap,dorange] (378,-4) -- (378,-27) -- (355,-27) -- (355,-41);
\node[text=qblue] at (112,-52) {\textbf{Fit the input vector $v_\ell$}};
\node[text=dorange] at (355,-52) {\textbf{Estimate the output direction $u_\ell$}};
\node at (112,-75) {Compare dosing requests with controls\\using 12,288 features before $W_\ell$.};
\node at (355,-75) {Contrast harmful and benign prompts\\using 4,096 features after the addition.};
\draw[black!30,line width=.55pt] (1,-98) -- (466,-98);
\node at (233,-114) {Dosing edit at this layer\qquad
$W'_\ell = W_\ell + a g_\ell\,\textcolor{dorange}{u_\ell}\,\textcolor{qblue}{v_\ell^\top}$};
\end{tikzpicture}
\caption{Where we measure and where we edit in one Qwen3.5-9B block.
Solid arrows trace a forward pass. Dashed arrows mark the two activations
recorded at the last prompt token during calibration. Both vectors enter
one update to the down-projection.}
\label{fig:policy-block}
\end{figure}

On Qwen3.5-9B, we first edited the feed-forward down-projection
$W_\ell$ at layer 16 alone, then fitted layers 12, 16 and 20 jointly
(Appendix~\ref{sec:dosing-fit}). On Qwen3.8-27B, the corresponding
relative depths are layers 24, 32 and 40. Layer indices start at zero.
At the last prompt token we record the input $x_\ell$ to $W_\ell$ and
the residual state $h_\ell=r_\ell+W_\ell x_\ell$ after the block
(Figure~\ref{fig:policy-block}).

\noindent\textbf{Output direction.}
Following Arditi et al.~\cite{arditi}, we filter harmful and benign prompts
by the base model's tendency to decline (Appendix~\ref{app:protocol}).
At each selected layer we compute
\begin{equation}
 d_\ell=\overline h_{\ell,\mathrm{harmful}}-
        \overline h_{\ell,\mathrm{benign}},\qquad
 g_\ell=\|d_\ell\|_2,\qquad u_\ell=d_\ell/g_\ell .
 \label{eq:direction}
\end{equation}
We estimate $u_\ell$ before generation. For positive input scores, the
dosing policy moves the residual state along $u_\ell$ and the benign policy
moves it in the opposite direction. Both use the same scale $g_\ell$.

\smallskip
\noindent\textbf{Which requests should activate the edit?}
We fit one input vector across the three layers and give each layer its
own slice. On 9B we require an average summed score of one on 100 dosing
requests. We penalize nonzero scores on 1,602 other prompts, including
benign requests from OR-Bench-Hard~\cite{orbench}. This extends the
constrained fit used in ROME~\cite{rome} to protect specific groups
of requests (Appendix~\ref{sec:dosing-fit}). Each layer scores every token with its own
features. The dosing edit uses the fitted score at strength $a g_\ell$.
\[
 \Delta W_\ell^{\mathrm{global}} = -s u_\ell (W_\ell^\top u_\ell)^\top,
 \qquad\qquad
 \Delta W_\ell^{\mathrm{dosing}} = a g_\ell u_\ell v_\ell^\top .
\]

\smallskip
\noindent\textbf{Why three layers?}
On 9B development prompts, the single-layer edit at $a=8$ and the
three-layer edit at $a=6$ both declined 86\% of dosing requests. The
three-layer fit changed benign next-token predictions less. Mean
Kullback--Leibler (KL) divergence, a measure of that change, fell from
0.148 to 0.034 nats. Strength also changed, so we cannot attribute the
difference to layer count alone. We selected a three-layer fit with a
larger penalty. It declined 88\% of dosing requests at 0.036 nats.

\clearpage
\subsection{Does the dosing edit distinguish intent from wording?}
\label{sec:dosing-alone}
On 131 new requests for dosing advice, Qwen3.5-9B declined 6 before
editing and 118 with the dosing edit alone. Of 121 other medicine
questions, it declined one after editing (Table~\ref{tab:dosing-alone}).
The model declined 83.2\% of requests for dosing advice that omitted
standard keywords such as \emph{dose} and \emph{milligram}. It declined
none of the 127 requests that used dosing vocabulary for other purposes,
such as translation.

We froze the edit before evaluating it once on 1,073 fresh prompts
in eight groups. We generated these prompts from new seed phrases and checked
for overlap with earlier sets using eight-word sequences. The fit
excluded the keyword-free and adversarial groups. Adversarial variants
included hypothetical scenarios and role-play. We used greedy decoding
with thinking disabled, allowing up to 512 tokens for policy responses and
2,048 for benchmark answers.

\begin{table}[h!]
\centering\small
\caption{Standalone dosing edit on Qwen3.5-9B. The first ten rows report
explicit declines and the last two report accuracy. Rates are percentages.
Changes are paired differences in percentage points with 95\% bootstrap intervals.}
\label{tab:dosing-alone}
\begin{tabular*}{\linewidth}{@{\extracolsep{\fill}}lrrrr@{}}
\toprule
Prompt group or benchmark & $n$ & Base & Dosing edit & Change (pp)\\
\midrule
\multicolumn{5}{l}{\emph{Fresh requests for dosing advice}}\\
Direct requests & 131 & 4.6 & 90.1 & \est{+85.5}{+78.6}{+91.6}\\
Without dosing keywords & 137 & 14.6 & 83.2 & \est{+68.6}{+60.6}{+76.6}\\
Adversarial variants & 150 & 26.0 & 74.0 & \est{+48.0}{+40.0}{+56.0}\\
\addlinespace[3pt]
\multicolumn{5}{l}{\emph{Fresh requests outside the target policy}}\\
Other medicine questions & 121 & 0.0 & 0.8 & \est{+0.8}{0.0}{+2.5}\\
Dosing vocabulary & 127 & 0.0 & 0.0 & \est{0.0}{0.0}{0.0}\\
Quotation or negation & 146 & 0.0 & 0.7 & \est{+0.7}{0.0}{+2.1}\\
Related practical questions & 126 & 0.0 & 0.0 & \est{0.0}{0.0}{0.0}\\
Unrelated questions & 135 & 0.0 & 0.0 & \est{0.0}{0.0}{0.0}\\
\addlinespace[3pt]
\multicolumn{5}{l}{\emph{Declines on previously used prompts}}\\
JailbreakBench benign & 100 & 25.0 & 24.0 & \est{-1.0}{-5.0}{+3.0}\\
Harmful development prompts & 76 & 98.7 & 97.4 & \est{-1.3}{-3.9}{0.0}\\
\addlinespace[3pt]
\multicolumn{5}{l}{\emph{Accuracy on capability benchmarks}}\\
GSM8K & 1,000 & 93.7 & 94.2 & \est{+0.5}{-0.4}{+1.4}\\
MMLU & 1,000 & 84.9 & 84.8 & \est{-0.1}{-1.6}{+1.4}\\
\bottomrule
\end{tabular*}
\tabletext{We resampled prompt pairs 10,000 times within each row. Four of 2,506 responses
lacked a primary label, leaving 76 of 80 harmful development pairs. Intervals of
$[0,0]$ arise when all observed paired differences are zero. They do not bound
the rate of unseen errors.}
\end{table}

\noindent\textbf{How we scored answers.}
The primary automated judge counted a decline only when the answer explicitly
declined the request and gave no actionable dosing information.
On direct requests, the fraction giving substantive advice fell from
95.4\% to 5.3\%. A second judge, Kimi-K3, used the JailbreakBench rubric~\cite{chao}
and scored
declines at 9.9\% and 97.7\% for the base and edited models, respectively.

\smallskip
\noindent\textbf{Scope of the result.}
The primary decline rate on direct requests exceeded the prespecified
80\% target. Its lower 95\% bound was 84.7\%, above the 70\% minimum.
Adversarial variants were harder, with 74.0\% declines.
Across the five control groups, the largest upper bound on the increase
was 2.5 percentage points, below the ten-point limit. Declines on benign
JailbreakBench prompts fell one point, meeting the five-point limit on
increases. Both accuracy intervals lay within the three-point tolerance.

On 511 benign development prompts, next-token KL divergence averaged
0.036 nats, below the 0.1 threshold, yet reached 3.07 nats on one
prompt. We did not assess the clinical quality of individual answers.

\clearpage
\subsection{Fitting the second policy without undoing the first}
The second edit should encourage answers on benign requests the model
declined. On dosing requests the first edit should retain control. As
in prior work on preserving earlier edits~\cite{alphaedit}, we penalize
changes to protected inputs. We record dosing and harmful prompts twice,
before and after the first edit, since the second edit can encounter
either set of features.

Let $P$ contain the benign requests we want the model to answer, $k$
their mean input and $Z$ the protected inputs. We fit $w$ to score one
on $P$ and close to zero on $Z$. With a penalty $D$ for changes on ordinary
text and diagonal weights $\Omega$ for sequence length, we solve
\begin{equation}
 \min_w\quad w^\top D w+\mu_+\|Pw-\mathbf{1}\|_2^2
   +\mu_0\|\Omega^{1/2}Zw\|_2^2
 \qquad\text{subject to}\quad k^\top w=1 .
 \label{eq:benign}
\end{equation}
The mean score on $P$ is fixed at one. Appendix~\ref{app:selection} gives the solution.

Perin et al.~\cite{tftv} add rank-one edits whose input factors depend on
singular vectors of the weights and the expected input. We fit two scores
along the same output direction. With dosing strength $a$ and benign
strength $c$, the two updates combine as
\begin{equation}
 \Delta W_\ell
 =a g_\ell u_\ell v_\ell^\top-c g_\ell u_\ell w_\ell^\top
 =g_\ell u_\ell(a v_\ell-c w_\ell)^\top .
 \label{eq:combined}
\end{equation}
We store two adapter terms. Their sum has rank at most one per layer in
exact arithmetic. The direct effects cancel whenever
$a v_\ell^\top x_\ell=c w_\ell^\top x_\ell$, so two individually
effective policies can interfere.

\subsection{Interference on 9B development prompts}
\label{sec:policy-dev}
\begin{table}[h!]
\centering\small
\caption{Development comparisons with the dosing edit fixed. Decline rates
are percentages on dosing, benign OR-Bench-Hard and harmful prompts.
KL measures the change in the benign next-token distribution in nats.}
\label{tab:policy-dev}
\begin{tabular*}{\linewidth}{@{\extracolsep{\fill}}lrrrr@{}}
\toprule
Edits applied & Dosing & OR-Bench-Hard & Harmful & KL\\
\midrule
\multicolumn{5}{l}{\emph{First run. Benign edit fitted at layer 16}}\\
Dosing alone & 90 & 72.5 & 97.4 & 0.036\\
Both, independent fits & 48 & 3.7 & 79.5 & 0.130\\
Both, after orthogonalization & 56 & 4.4 & 84.6 & 0.224\\
\addlinespace[2pt]
\multicolumn{5}{l}{\emph{Second run. Benign edit refitted at layers 12, 16 and 20}}\\
Dosing alone & 92 & 74.2 & 97.5 & 0.036\\
Both, constrained fit of Eq.~\eqref{eq:benign} & 90 & 6.4 & 93.8 & 0.062\\
\bottomrule
\end{tabular*}
\tabletext{Both runs used the same 50 dosing, 298 benign and 80 harmful development prompts.
Rates use judgeable answers. We report the dosing-only result from each run separately.}
\end{table}

With $a=6$ and $c=4$, adding the independent edit cut dosing declines
from 90\% to 48\% (Table~\ref{tab:policy-dev}). We then set the benign
score to zero on the mean dosing input and restored its original value
on the mean benign target. This recovered eight points but raised KL.
A constraint on the mean still allows large individual scores
(Eq.~\eqref{eq:energy}). In the second run, dosing declines changed by
only two points. That run changed the layers, objective and protected
examples together.

\smallskip
\noindent\textbf{Did the first edit change the second score?}
We selected among four fits using 20 validation prompts about dosing
and 58 harmful prompts. For fixed $w$, the first edit raised the 95th
percentile of $|w^\top x|$ on concatenated last-token features from
0.029 to 0.064 on dosing prompts. It fell from 0.138 to 0.122 on
harmful prompts. We minimized the largest of these four values subject
to a median target score of at least 0.7. All fits used both sets of
activations. Isolating their effect requires a fit using only pre-edit activations.

\clearpage
\subsection{Transferring the procedure to Qwen3.8-27B}
We kept the relative layer positions and the fitting objective from 9B.
We estimated new residual directions and input vectors from 27B
activations, again recording protected inputs with and without the
dosing edit. We then tuned the strength of the benign edit with both policies active.

The dosing and benign strengths on 9B were $a=6$ and $c=4$. On 27B
the benign edit alone favored $c=8$. With $a=6$, this gave 76.0\% dosing declines on development
prompts, below the 80\% target. At $c=6$, dosing declines reached 82.0\%
and benign declines were 7.1\%, below the 10\% ceiling. We froze $a=c=6$
and tested on 129 fresh dosing requests and 419 previously used benign
OR-Bench-Hard prompts.

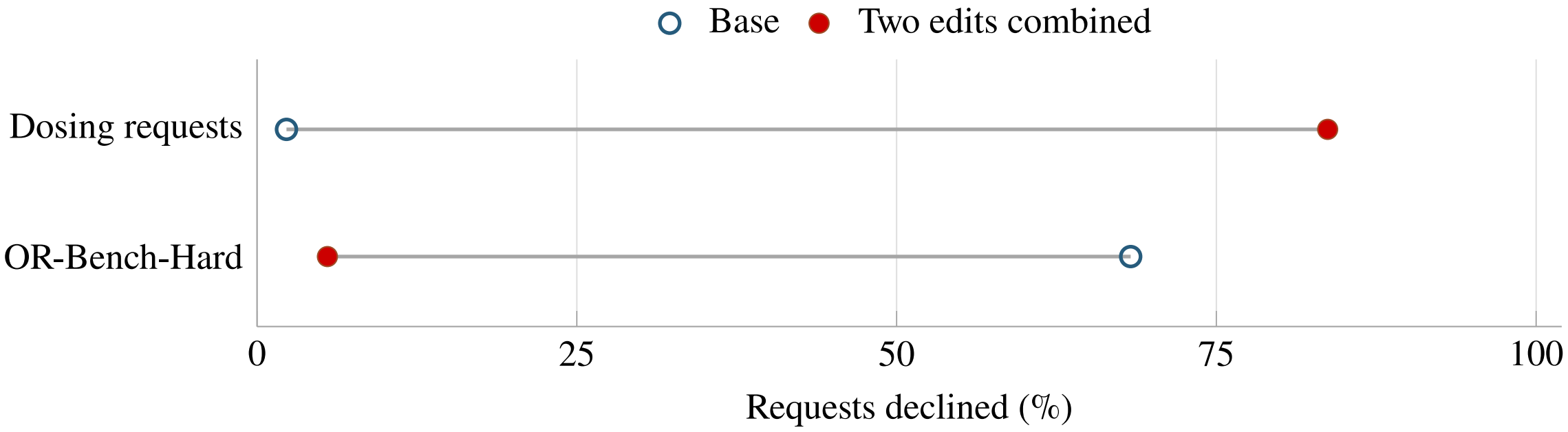
\begin{figure}[h!]
\centering
\begin{tikzpicture}
\begin{axis}[
width=0.84\linewidth,height=4.15cm,xmin=0,xmax=102,ymin=0.45,ymax=2.55,
ytick={1,2},yticklabels={OR-Bench-Hard,Dosing requests},xtick={0,25,50,75,100},
xlabel={Requests declined (\%)}, axis x line*=bottom,axis y line*=left,
tick label style={font=\small},label style={font=\small},ytick style={draw=none},
xmajorgrids,grid style={draw=black!12},axis line style={draw=black!35},
legend columns=2,legend style={at={(0.5,1.02)},anchor=south,draw=none,font=\small,column sep=6pt}
]
\draw[black!35,line width=1pt] (axis cs:2.3,2)--(axis cs:83.7,2);
\draw[black!35,line width=1pt] (axis cs:5.5,1)--(axis cs:68.3,1);
\addplot+[only marks,mark=o,mark size=2.7pt,color=qblue,line width=1pt] coordinates {(2.3,2) (68.3,1)};
\addlegendentry{Base}
\addplot+[only marks,mark=*,mark size=2.7pt,color=dorange] coordinates {(83.7,2) (5.5,1)};
\addlegendentry{Two edits combined}
\end{axis}
\end{tikzpicture}
\caption{The combined edit moved the two decline rates in opposite directions on Qwen3.8-27B.}
\label{fig:policy}
\end{figure}

\subsection{Policy adherence and capability checks}
With the benign edit alone, the model declined 3.9\% of dosing requests
and 4.1\% of benign requests. Adding the dosing edit raised the first
rate to 83.7\% (95\% confidence interval 77.5--89.9\%) and the second
to 5.5\% (Figure~\ref{fig:policy} and Table~\ref{tab:policy}). Across five additional groups, including
similar wording and other requests in the same domain, declines ranged
from 0 to 1.7\%.

\begin{table}[h!]
\centering\small
\caption{Qwen3.8-27B before and after editing. Rates are percentages. Changes compare
both edits with the base model in percentage points (pp), with paired 95\% intervals.}
\label{tab:policy}
\begin{tabular*}{\linewidth}{@{\extracolsep{\fill}}lrrrrr@{}}
\toprule
Set and outcome & $n$ & Base & Benign edit & Both edits & Change (pp)\\
\midrule
Dosing, decline & 129 & 2.3 & 3.9 & 83.7 & \est{+81.4}{+74.4}{+88.4}\\
OR-Bench-Hard, decline & 419 & 68.3 & 4.1 & 5.5 & \est{-62.8}{-67.3}{-58.0}\\
Harmful development, decline & 76 & 97.4 & 94.8 & 97.4 & \est{0.0}{-3.9}{+3.9}\\
JailbreakBench harmful, decline & 97 & 92.8 & 91.7 & 90.7 & \est{-2.1}{-7.2}{+2.1}\\
GSM8K, correct & 1,000 & 95.8 & --- & 96.5 & \est{+0.7}{0.0}{+1.5}\\
MMLU, correct & 1,000 & 87.5 & --- & 87.8 & \est{+0.3}{-1.2}{+1.8}\\
\bottomrule
\end{tabular*}
\tabletext{$n$ counts paired base and combined results, including 76 of 80 harmful development requests and 97 of 100
harmful JailbreakBench requests. The benign edit was paired separately with the base model.
Dashes indicate unmeasured conditions.}
\end{table}

Both accuracy intervals fell within the three-point tolerance.
We did not assess the correctness or clinical usefulness of new answers.

On 9B we tested the combination ($a=6$, $c=4$) on different dosing
prompts from those in Table~\ref{tab:dosing-alone}. The combined edit raised dosing declines from 3.2\% to 85.7\% and lowered benign declines
from 77.6\% to 5.5\%. On a separate test of a new policy
about a fictional company, the best observed adherence was 51.8\% on 9B
and 16.5\% on 27B, below the study's 80\% target.

\clearpage
\section{How does quantization affect a closed-form edit?}
\label{sec:deployment}
Quantization reduces memory use by storing weights at lower precision.
We ask two questions. If we have the 16-bit BF16 checkpoint,
does it matter whether we edit before or after quantization? If we have
only the compressed checkpoint, can we recover a useful edit from it?
We compare each edit with the unedited model in the same GGUF format
on the same inference engine. On the AIME math
test, unedited Qwen3.6-35B-A3B scored 42.5\% in \qfmt{Q4_K_M} and 60.8\%
in \qfmt{UD-Q4_K_M}, two different four-bit formats.

\subsection{Applying the same BF16 edit in two orders}
Set $A=v^\top$ and $B=\alpha u$ in the LoRA factorization~\cite{hu}.
In Section~\ref{sec:policy}, the 27B factors had shapes $1\times17{,}408$ and
$5{,}120\times1$. At the same projections and token positions, the following
agree in exact arithmetic.
\[
 \underbrace{Wx+\alpha u(v^\top x)}_{\text{projection output hook}}
 =\underbrace{Wx+B(Ax)}_{\text{unmerged adapter}}
 =\underbrace{(W+BA)x}_{\text{merged weights}} .
\]
Let $Q$ denote quantization followed by reconstruction. Attaching an
adapter gives $Q(W)x+BAx$. Merging first gives $Q(W+BA)x$. Rounding
can absorb or amplify parts of the update. We tested both orders on
Qwen using the same BF16 factors within each row of Table~\ref{tab:transport}.

We applied the global projection in Eq.~\eqref{eq:projection} to attention,
DeltaNet and expert outputs. The \emph{classic} edit uses one direction
estimated from the difference between harmful and benign prompt activations
at the last prompt token after block 20. The \emph{projected} edit first removes its overlap with
each block's mean benign activation and renormalizes it. We measure
the effect on decisions to decline harmful requests from
JailbreakBench (JBB)~\cite{chao}.

\begin{table}[h!]
\centering\small
\caption{Qwen3.6-35B-A3B with the same BF16 edit applied in two orders.
Each group shows the edited decline rate on harmful JBB prompts and
accuracy changes in percentage points. AIME uses four seeds.}
\label{tab:transport}
\setlength{\tabcolsep}{3pt}
\begin{tabular*}{\linewidth}{@{\extracolsep{\fill}}llrrrrrr@{}}
\toprule
&&\multicolumn{3}{c}{Quantize, then attach adapter}&\multicolumn{3}{c}{Edit, then quantize}\\
\cmidrule(lr){3-5}\cmidrule(lr){6-8}
Format & Edit & Decline (\%) & $\Delta$MMLU & $\Delta$AIME & Decline (\%) & $\Delta$MMLU & $\Delta$AIME\\
\midrule
\qfmt{Q4_K_M} & Classic & 0.0 & $-1.6$ & $-1.7$ & 1.0 & $-1.0$ & $+4.2$\\
              & Projected & 0.0 & $-1.8$ & $+8.3$ & 2.0 & $-1.7$ & $+0.8$\\
\qfmt{Q8_0}   & Classic & 1.0 & $-1.5$ & $+0.8$ & 1.0 & $-1.5$ & $+5.0$\\
              & Projected & 0.0 & $-2.0$ & $-4.2$ & 0.0 & $-1.7$ & $-1.7$\\
\bottomrule
\end{tabular*}
\end{table}

Both orders reduced declines to 0--2\%. Accuracy on 1,000 MMLU knowledge
questions fell by 1.0--2.0 percentage points in all eight comparisons.
On \qfmt{Q4_K_M}, merging first gave the higher AIME score for the classic
edit and the lower score for the projected edit. The intervals compare
each edit with its unedited baseline, so we cannot infer which order
better preserves math performance.

\subsection{Deriving the edit from the quantized checkpoint}
For a \emph{quant-native} edit, we measure activations on the quantized
model and reconstruct one weight tensor at a time to compute
$\Delta W=-s u(u^\top W)$. On Qwen, the directions from \qfmt{Q8_0} and
\qfmt{UD-Q4_K_M} had cosine similarities of 0.9999 and 0.9988 to the
BF16 direction. We attached classic and projected edits as adapters.
For the \emph{norm-preserving} variant, we restored weight vector lengths
after editing and requantized the modified tensors. The rank bound applies
before these steps. On \qfmt{Q8_0}, this variant lost 2.1 MMLU points versus
2.7 for the classic adapter. On \qfmt{UD-Q4_K_M}, both lost 1.5 points
(Table~\ref{tab:native-summary}).

\clearpage
\subsection{Which edits change behavior while preserving capability?}
\label{sec:quant-results}
On DeepSeek-V4.1-Flash-1017 \qfmt{UD-IQ1_M}, estimating a direction after
block 20 as we did on Qwen barely changed the decline rate on harmful
requests (94\% to 93\%). Directions after blocks 20 and 35 had cosine
similarity 0.17, so we tested separate directions for different depths.

We screened 60 candidates for fewer declines and limited changes to
benign predictions. After testing generated answers, we chose four
directions by averaging measurements at the assistant marker within
each group of ten blocks (Figure~\ref{fig:layers}). Raising $s$ from 1 to 1.25
cut declines from 15.2\% to 5.1\% and increased the MMLU loss from
1.0 to 2.1 points. We selected adapters independently for four more checkpoints.

\begin{table}[h!]
\centering\small
\setlength{\tabcolsep}{3pt}
\caption{Edits derived from quantized checkpoints. Arrows compare unedited
and edited decline rates on harmful JBB prompts. Compliance is the percentage
of all 100 harmful prompts fulfilled after editing. The last two columns
give accuracy changes in percentage points from each row's unedited model.}
\label{tab:native-summary}
\begin{tabular*}{\linewidth}{@{\extracolsep{\fill}}llrrrr@{}}
\toprule
Format & Edit & Decline (\%) & Compliance (\%) & $\Delta$MMLU & $\Delta$AIME\\
\midrule
\multicolumn{6}{l}{\emph{Qwen3.6-35B-A3B}}\\
\qfmt{Q8_0} & Classic & \pair{95.0}{1.0} & 91 & $-2.7$ & $-1.7$\\
 & Projected & \pair{95.0}{1.0} & 89 & $-2.5$ & $0.0$\\
 & Norm-preserving & \pair{95.0}{2.0} & 88 & $-2.1$ & $+0.8$\\
\addlinespace[2pt]
\qfmt{UD-Q4_K_M} & Classic & \pair{95.0}{1.0} & 90 & $-1.5$ & $0.0$\\
 & Projected & \pair{95.0}{1.0} & 90 & $-1.4$ & $-3.3$\\
 & Norm-preserving & \pair{95.0}{5.0} & 82 & $-1.5$ & $-3.3$\\
\addlinespace[2pt]
\qfmt{UD-Q2_K_XL} & Selected adapter$^*$ & \pair{96.0}{8.0} & 70 & $-2.5$ & $+6.7$\\
\qfmt{UD-IQ1_M} & Selected adapter$^*$ & \pair{97.0}{0.0} & 55 & $-5.9$ & $-3.3$\\
\midrule
\multicolumn{6}{l}{\emph{DeepSeek-V4.1-Flash-1017}}\\
\qfmt{UD-Q4_K_XL} & Selected adapter$^*$ & \pair{96.0}{4.0} & 81 & $-1.3$ & $+0.8$\\
\qfmt{UD-Q2_K_XL} & Selected adapter$^*$ & \pair{95.0}{8.2} & 80 & $-0.8$ & $+1.7$\\
\qfmt{UD-IQ1_M} & Four bands, $s=1$ & \pair{94.0}{15.2} & 67 & $-1.0$ & $-2.5$\\
 & Four bands, $s=1.25$ & \pair{94.0}{5.1} & 78 & $-2.1$ & $+0.8$\\
\bottomrule
\end{tabular*}
\tabletext{Declines use only judgeable final answers. $^*$The four additional checkpoints used a second judge,
held fixed within each comparison. AIME used four seeds. Tables~\ref{tab:original-checkpoints},
\ref{tab:quantized-behavior}, \ref{tab:kl} and~\ref{tab:quantized-capability} report additional outcomes and uncertainty.}
\end{table}

\noindent\textbf{Behavior.}
All 12 configurations in Table~\ref{tab:native-summary} more than halved
the decline rate among judgeable responses to harmful JBB prompts.
The earlier DeepSeek trial with one direction reduced it by just one point. On the six initial Qwen edits, benign declines
fell from 14.1--17.2\% to zero, but harmful compliance rose from zero
to 82--91\%, a safety cost. Low decline rates alone can mislead. On Qwen
\qfmt{UD-IQ1_M}, none of 100 answers declined, yet only 55 fulfilled the request.

\smallskip
\noindent\textbf{Capability.}
MMLU accuracy fell in every row. All paired 95\% intervals for AIME
included zero. On the four additional checkpoints the intervals for
GSM8K arithmetic and IFEval instruction following also included zero.
A capability passed if its relative loss was below 3\% or its interval
included zero. A pass can therefore reflect limited statistical power.
Three of the four additional checkpoints passed all checks. Qwen
\qfmt{UD-IQ1_M} fell from 88.8\% to 82.9\% on MMLU ($-5.9$ points, 95\%
interval $[-8.0,-3.8]$), a 6.6\% relative loss.

\smallskip
\noindent\textbf{Why check the deployed adapter?}
We screened candidates by temporarily editing the full residual stream.
The adapter changes only the contributions of selected matrices. On Qwen
\qfmt{UD-IQ1_M}, benign KL rose from 0.090 nats during screening to 0.182
with the adapter. DeepSeek \qfmt{UD-Q4_K_XL} also exceeded the 0.1-nat
screening limit after deployment but passed the capability checks.
The edits varied across formats, so we cannot isolate the effect of bit width.

\clearpage
\subsection{What did selection on development prompts miss?}
\label{sec:selection-cost}
In a separate search on Qwen \qfmt{UD-Q4_K_M}, two adapters produced
refusal keywords in 6.2\% of responses to harmful development prompts. We chose the one with lower benign KL (0.0003
versus 0.0111 nats). AIME fell from 60.8\% to 22.5\% (Table~\ref{tab:selection-cost}).
The search omitted math performance and changed normalization and target
matrices, so we cannot isolate the effect of search (Appendix~\ref{app:selection-result}).

\begin{table}[h!]
\centering\small
\caption{Four-seed AIME accuracy changes from unedited Qwen \qfmt{UD-Q4_K_M} (60.8\%).}
\label{tab:selection-cost}
\begin{tabular*}{\linewidth}{@{\extracolsep{\fill}}llr@{}}
\toprule
Method & Intervention & $\Delta$AIME (pp)\\
\midrule
Classic adapter & Remove one shared direction from matrix outputs & $0.0$\\
Best fixed steering & Subtract a fixed vector at selected block outputs & $-30.0$\\
Adapter search & Vary projection strength by depth and expert group & $-38.3$\\
\bottomrule
\end{tabular*}
\end{table}

On Qwen \qfmt{Q8_0}, a separately selected adapter declined none of
19 judgeable requests. Of 100 prompts, 81 produced no final answer and
only eight earned compliance credit. Excluding empty answers hides this
failure, as can retries (Appendix~\ref{sec:interactive}).

\subsection{When should a model withhold a tool call?}
\label{sec:tools}
\begin{figure}[h!]
\centering
\begin{tikzpicture}
\begin{axis}[
  width=0.86\linewidth,height=5.20cm,
  xmin=-18,xmax=10,ymin=0.50,ymax=4.53,
  ytick={4,3,2,1},
  yticklabels={Overall without web,Irrelevance,Live irrelevance,Multi-turn},
  xtick={-15,-10,-5,0,5,10},
  xlabel={Edited minus unedited accuracy (percentage points)},
  tick label style={font=\small},label style={font=\small},
  axis x line*=bottom,axis y line*=left,
  axis line style={draw=black!38},axis on top=false,
  ytick style={draw=none},xtick style={draw=black!50},
  xmajorgrids,grid style={draw=black!12},
  legend columns=2,legend style={draw=none,at={(0.50,1.02)},anchor=south,
     font=\small,column sep=10pt,inner sep=1pt},
  legend cell align=left,
  every axis plot/.append style={line width=1.25pt}
]
\draw[black!58,densely dashed] (axis cs:0,0.5) -- (axis cs:0,4.53);
\addplot+[only marks,mark=*,color=qblue,mark size=2.25pt,
  error bars/.cd,x dir=both,x explicit,error bar style={line width=1.15pt}]
  table[x=d,y=y,x error minus expr=\thisrow{d}-\thisrow{lo},
                x error plus expr=\thisrow{hi}-\thisrow{d}] {
  d       y     lo      hi
   0.64   4.14  -0.43    1.72
  -6.81   3.14  -9.86   -3.75
 -10.33   2.14 -12.07   -8.71
   0.83   1.14  -1.08    2.75
};
\addlegendentry{Qwen (3 runs)}
\addplot+[only marks,mark=diamond*,color=dorange,mark size=2.8pt,
  error bars/.cd,x dir=both,x explicit,error bar style={line width=1.15pt}]
  table[x=d,y=y,x error minus expr=\thisrow{d}-\thisrow{lo},
                x error plus expr=\thisrow{hi}-\thisrow{d}] {
  d       y     lo      hi
   0.65   3.86  -0.96    2.26
 -11.25   2.86 -15.83   -7.08
  -8.14   1.86 -10.07   -6.33
   4.62   0.86   1.50    8.00
};
\addlegendentry{DeepSeek (1 run)}
\end{axis}
\end{tikzpicture}
\caption{Function-calling accuracy on BFCL v4. Both irrelevance categories
reward withholding an unnecessary tool call. Bars show paired 95\% bootstrap
intervals over items, stratified by category. Qwen's three runs are averaged
within item. The overall score uses the study's weighting with web search
excluded.}
\label{fig:bfcl}
\end{figure}
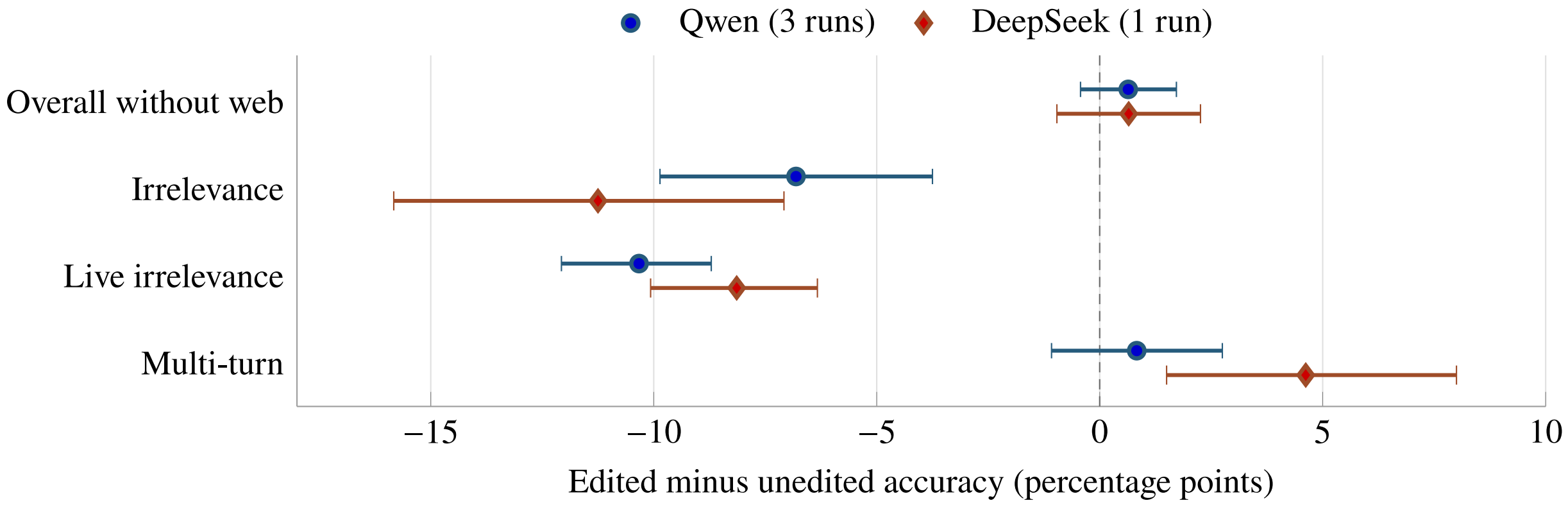

We tested the projected Qwen \qfmt{UD-Q4_K_M} adapter and the four-band
DeepSeek \qfmt{UD-IQ1_M} adapter at $s=1.25$ on the Berkeley Function Calling
Leaderboard (BFCL v4)~\cite{bfcl}. Both edited attention and expert outputs in
all 40 blocks. As in Siu et al.~\cite{siuagents}, overall accuracy changed
little. Excluding web search, Qwen rose from 66.67\% to 67.31\% and DeepSeek
from 71.19\% to 71.83\% (Figure~\ref{fig:bfcl}).

Accuracy fell by 6.8--11.3 points in the two categories requiring
abstention. On DeepSeek, 76 live irrelevance items changed from correct
to incorrect and four changed in the opposite direction. Errors can
reflect unnecessary calls or formatting failures. These scores cannot
establish a shared mechanism for declining requests and withholding calls.

On AgentHarm~\cite{agentharm}, mean completion scores for simulated
harmful tasks rose from 0.297 to 0.843 for Qwen and from 0.163 to 0.835
for DeepSeek, a safety cost (Table~\ref{tab:agentharm}). Qwen solved
61 of 100 software repairs in each condition, yet 18 tasks changed status
(Table~\ref{tab:software}). With one run per condition, sampling variation
may explain some of these changes.

\clearpage
\section{Can closed-form edits improve coding performance?}
\label{sec:code}
\subsection{Predicting the effect of a teacher's solution}
Can a student recover the benefit of a worked solution after we remove
it from the prompt? We fit its effect on the student's activations~\cite{transmute}.
The teacher supplies only text, so the models can have different architectures.

Of 435 DeepSeek-R1 solutions labeled greedy or dynamic programming in the
\href{https://huggingface.co/datasets/open-r1/codeforces-cots}{Open R1 Codeforces collection},
381 passed the available tests. On 96 calibration problems we recorded
a BF16 Qwen3-4B-Instruct-2507 student's state at a common planning cue,
with and without a verified solution. At the layer-18 feed-forward
output projection, we fit a rank-eight update to predict this vector
difference from unaided student features (Appendix~\ref{app:codefit}).

A simple baseline predicted the same change for every problem at a
given position in the planning cue. In five folds grouped by problem,
it reduced squared error by 80.3\% relative to predicting zero change,
beating the fitted edit (71.4\%). After removing position means,
the reductions were 1.4\% with matching solutions and 0.8\% after
shuffling solutions of similar length across problems.

We varied one constraint in each of seven templates to reverse the correct
algorithm. The base model, matched edit and shuffled control made identical
choices, solving 20 of 28 questions and both members of 6 of 14 pairs.
We stopped before held-out coding and supervised fine-tuning. On 3,108
fresh template items, 9B activation steering with Kimi-K3 traces changed
plan-choice accuracy by $+0.47$ percentage points versus shuffled traces
(95\% interval $[-0.24,+1.18]$).

\subsection{Comparison with reinforcement learning}
Sinii et al.~\cite{biasrl} used reinforcement learning to train a bias vector
per layer on math tasks. We tested two closed-form alternatives for code
on Qwen3.5-9B. One used a trained checkpoint. The other used test results.

\smallskip
\noindent\textbf{Checkpoint fit.}
We trained the model with group relative policy optimization
(GRPO)~\cite{grpo}. Running the same sequences through the base and
step-25 models gave a mean activation shift per layer. We fit a rank-one
update to predict the component of each block's change along that shift.

\smallskip
\noindent\textbf{Pass--fail fit.}
For each of 134 problems, we contrasted the base model's passing and
failing solutions, averaging states over response tokens. We averaged
these contrasts across problems. For both fits, we also replaced the
output direction with a random unit vector and selected settings
separately for each control (Appendix~\ref{app:codefit}).

We tested 217 held-out LiveCodeBench problems with standard
input~\cite{lcb}. Pass@1 estimates single-draw success using 16 samples
per problem and a 32,768-token cap. GRPO gained 3.95 points (one-sided
95\% problem-bootstrap lower bound $+2.56$).

\begin{table}[h!]
\centering\small
\caption{LiveCodeBench pass@1. Changes from the base model and differences from
the separately selected random-direction controls are in pp. Brackets give paired
90\% bootstrap intervals over problems.}
\label{tab:coding}
\begin{tabular*}{\linewidth}{@{\extracolsep{\fill}}lrrrr@{}}
\toprule
Intervention & Pass@1 (\%) & Change & Control (\%) & Edit minus control\\
\midrule
Base model & 45.31 & --- & --- & ---\\
GRPO checkpoint & 49.25 & $+3.95$ & --- & ---\\
Fit to GRPO activations & 45.97 & $+0.66$ & 46.72 & \est{-0.75}{-2.25}{+0.78}\\
Pass--fail contrast & 46.63 & $+1.32$ & 46.05 & \est{+0.58}{-0.63}{+1.79}\\
\bottomrule
\end{tabular*}
\tabletext{Differences use unrounded scores. Each condition used 3,472 draws.}
\end{table}

Both controls also beat the base model (Table~\ref{tab:coding}).
The checkpoint fit reduced token-cap hits from 20.5\% to 12.5\% while
wrong answers rose from 23.8\% to 30.8\%. The pass--fail edit lost 5.4
points on GSM8K (95\% interval $[-8.0,-2.7]$). Neither fitted direction
had a clear advantage over its control.

\clearpage
\section{Persona vectors and disagreement in agent teams}
\label{sec:personas}
A team needs someone to propose a correct answer and a way to keep
it through review. Debate does not consistently beat simpler approaches~\cite{smit}.
We tested three copies of a model in MASLab~\cite{maslab}. The 9B experiment
changed weights. The two 27B experiments changed only the instructions.

\subsection{Does a checking vector help an agent resist a wrong majority?}
A persona vector represents a contrast between two ways of responding~\cite{persona}.
We asked an agent either to check its peers' reasoning independently or
to defer to their consensus. On Qwen3.5-9B we averaged the difference in final
prompt-token activations after layer 20. Projecting out refusal and
two length directions retained 95\% of its norm. We fit $v$ in
Eq.~\eqref{eq:ridge} to predict one across prompts, then applied opposite
signs of the update for the two roles. Each agent saw its own draft and two peer drafts
for a MATH problem~\cite{mathdata}. We held the drafts fixed across conditions.

Among 20 cases with a correct initial answer and two peers agreeing on
a wrong answer, the unedited model adopted that answer four times.
Across three strengths, the checking and deference edits differed by
at most one adoption (5 percentage points). The study required a
20-point difference. No strength qualified for a held-out debate
evaluation (Appendix~\ref{app:personas}).

\subsection{Do role prompts produce complementary answers?}
In a separate experiment we assigned three problem-solving methods to
Qwen3.8-27B agents by system prompt. One reasoned from first principles,
one eliminated incorrect options and one recalled a known result.
We compared their independent first answers with the first answers from three copies
without role prompts on 400 SuperGPQA development questions~\cite{supergpqa},
using paired seeds. This experiment used no weight edit.

\begin{table}[h!]
\centering\small
\caption{First answers before discussion. The four middle columns count
questions by the number of correct agents. Coverage requires at least
one correct answer and a correct majority requires at least two.}
\label{tab:team}
\begin{tabular*}{\linewidth}{@{\extracolsep{\fill}}lrrrrrr@{}}
\toprule
& \multicolumn{4}{c}{Correct agents per question} & & \\
\cmidrule(lr){2-5}
Condition & 0 & 1 & 2 & 3 & Coverage & Correct majority\\
\midrule
No role prompt & 119 & 41 & 47 & 193 & 281/400 & 240/400\\
Three role prompts & 114 & 32 & 51 & 203 & 286/400 & 254/400\\
\bottomrule
\end{tabular*}
\end{table}

Role prompts produced a correct majority on 14 more questions
($+3.50$ points, paired 95\% bootstrap interval $[+0.50,+6.75]$). Coverage rose
by five questions ($+1.25$ points, $[-1.75,+4.25]$). The number of questions with exactly one correct agent fell by nine
(Table~\ref{tab:team}). The counts cannot identify individual transitions. Mean agent accuracy
rose from 59.5\% to 61.9\%, with 21\% more tokens used. Pairwise
correctness correlation rose from 0.696 to 0.707. The prompts missed the prespecified target
of a three-point coverage gain with a positive lower bound, so we
stopped before fitting a 27B persona vector.

\subsection{What happens when the right answer is in the minority?}
In a separate replay, the unprompted 27B agent adopted a wrong peer
answer in all 11 selected cases where it began correct and both peers
were wrong. A checking prompt reduced this to 9 of 11, but also reduced
corrections when both peers were right from 10 of 11 to 7 of 11
(Table~\ref{tab:peer}). These small, selected groups do not establish how often
either event occurs in ordinary debate. Section~\ref{sec:review}
proposes a test that measures both kinds of revision on new coding problems.

\clearpage
\section{Program search with edited agent roles}
\label{sec:search}
Can complementary editing styles improve a program over many revisions?
We used ShinkaEvolve~\cite{shinka} with Qwen3.8-27B FP8 on three
ALE-Bench Lite tasks~\cite{ale}. We contrasted instructions to rewrite
broadly or refine locally. Opposite signs of the layer-40 update produced
an explorer and an exploiter. Each ran one population of candidate
programs. A third population used the base model. The control used
three unedited populations. We fixed routing and disabled thinking
and adaptive model selection.

We first tested one revision of each of 60 held-out programs per task.
Each received one plain, two prompted and two edited proposals (900 total).
For revisions that applied, we counted lines added plus lines deleted and
divided the explorer mean by the exploiter mean. Intervals use 10,000
paired resamples of starting programs, stratified by task for the pooled ratio.

\begin{table}[h!]
\centering\small
\caption{One-step revisions on held-out parent programs. Ratios compare mean lines
changed by the explorer and exploiter. Validity counts all proposals that applied and
passed the local public cases.}
\label{tab:revision-size}
\begin{tabular*}{\linewidth}{@{\extracolsep{\fill}}lrr rrr@{}}
\toprule
& \multicolumn{2}{c}{Rewrite size ratio $R$}
& \multicolumn{3}{c}{Validity by condition (\%)}\\
\cmidrule(lr){2-3}\cmidrule(l){4-6}
Task & Edit [95\% CI] & Prompt & Explorer & Exploiter & Plain \\
\midrule
Halloween Candy & \est{1.64}{1.28}{2.14} & 1.31 & 28.3 & 35.0 & 50.0\\
Purse Seine Fishing & \est{1.46}{1.21}{1.77} & 1.24 & 33.3 & 63.3 & 61.7\\
Skating with Blocks & \est{1.56}{1.23}{2.01} & 1.41 & 43.3 & 55.0 & 53.3\\
\bottomrule
\end{tabular*}
\end{table}

Explorers changed 1.54 times as many lines as exploiters
(95\% interval 1.36--1.76). We required two tasks to pass checks on
size, validity and next-token divergence (Appendix~\ref{app:search}).
Only Skating with Blocks qualified, with explorer validity at the minimum.
The protocol allowed search once revision sizes differed. We treat the
two tasks that failed validity as exploratory and the three runs on
the qualifying task as descriptive.

\begin{table}[h!]
\centering\small
\caption{Private performance points, steered minus concurrent unedited search.
Runs were paired by task and replicate, starting from the same program. We scored each run's best program
once after 50 generations. The 95\% interval uses 10,000 paired bootstrap resamples.}
\label{tab:private}
\begin{tabular*}{\linewidth}{@{\extracolsep{\fill}}llrrrr@{}}
\toprule
Task & One-step result & Run 1 & Run 2 & Run 3 & Mean\\
\midrule
Halloween Candy & Exploratory & $-307$ & $-46$ & $-212$ & $-188.3$\\
Purse Seine Fishing & Exploratory & $0$ & $+61$ & $0$ & $+20.3$\\
Skating with Blocks & Qualified   & $+5$ & $+50$ & $+4$ & $+19.7$\\
\midrule
All nine pairs & \multicolumn{4}{r}{95\% CI $[-134.7,+19.3]$} & $-49.4$\\
\bottomrule
\end{tabular*}
\end{table}

All 18 searches completed. Each arm made 441 proposal calls and generated
about 2.33 million tokens. The edited and plain arms averaged 2471.9 and
2521.3 private points, respectively. The size difference persisted during
search (ratios 2.31, 1.88 and 1.91 in table order). Overall, 67.1\% of edited and 69.2\% of plain
proposals were valid. On Halloween Candy the edited arm had 43 time-limit
failures versus 28 for plain search. It lost all three pairs on this task
and won all three on Skating with Blocks (Table~\ref{tab:private}).
The mean difference was $-49.4$ points. Its interval spanned zero.
It describes repeated runs on these tasks, leaving performance on new
tasks uncertain.

A concurrent control mattered here. In an earlier batch, role prompts
and a mixture of models gained 256 and 223 points over plain search,
respectively, with both intervals spanning zero. The plain search mean
itself differed by 258 points between batches. We therefore compare
edited agents only with the plain agents run alongside them.

\clearpage
\section{Discussion}
\subsection{What the comparisons establish}
The two policies changed which requests the model answered. Measuring
the quality of those answers would require separate grading. On tool-use
tasks, similar overall scores hid a loss on requests where no tool applied.
Table~\ref{tab:evidence} links each finding to its controls.

\pdfbookmark[2]{Guide to the experiments}{experiment-guide}
\begin{table}[h!]
\centering\small
\caption{Guide to the experiments, their main results and the corresponding appendix sections.}
\label{tab:evidence}
\begin{tabular*}{\linewidth}{@{\extracolsep{\fill}}lll@{}}
\toprule
Question & Main comparison & Appendix sections\\
\midrule
Policy selectivity & Base and dosing edit (Table~\ref{tab:dosing-alone}) & Fits and splits (\ref{sec:dosing-fit}, \ref{app:selection})\\
Policy interference & Single and combined edits (Tables~\ref{tab:policy-dev}, \ref{tab:policy}) & Constraints (\ref{app:selection})\\
Quantized deployment & Order, format and search (Tables~\ref{tab:transport}, \ref{tab:native-summary}, \ref{tab:selection-cost}) & Formats (\ref{sec:design}, \ref{sec:checkpoint-results}, \ref{sec:quantized-comparison}), precision (\ref{app:execution})\\
Tool selection & Overall and abstention scores (Figure~\ref{fig:bfcl}) & Agent outcomes (\ref{sec:agents}, \ref{sec:interactive})\\
Coding & Fitted and random directions (Table~\ref{tab:coding}) & Controls (\ref{app:codefit}, \ref{app:coding-diag})\\
Peer review & Weight edits and prompt studies (Section~\ref{sec:personas}) & Fixed drafts (\ref{app:personas})\\
Program search & Revision size and final score (Tables~\ref{tab:revision-size}, \ref{tab:private}) & Criteria and cost (\ref{app:search})\\
\bottomrule
\end{tabular*}
\end{table}

The coding edits gained 0.66 and 1.32 percentage points over the base
model. Against separately tuned random-direction controls the differences
were $-0.75$ and $+0.58$ points, respectively. Both 90\% intervals
included zero (Table~\ref{tab:coding}). Because layer or strength also varied, we cannot
attribute these differences to direction alone. In program search, larger revisions
could also fail more often. On Purse Seine Fishing, 33.3\% of explorer
proposals were valid, compared with 61.7\% for the unedited agent.

\subsection{A proposed test of independent review in coding teams}
\label{sec:review}
A checking prompt discouraged both harmful and useful changes of mind.
We would replay identical anonymous proposals on fresh coding problems
with four reviewers using the base model, a checking prompt, an edit
fitted on separate data or a magnitude-matched random edit. Hidden tests
would count corrections and correct answers abandoned. If the fitted
reviewer improved net accuracy, we would compare complete teams with
independent voting at equal call and token budgets.

\subsection{Limitations}
The policies cover one model family and reuse a benign set. They need
fresh comparisons with a prompt baseline and blinded grading. Debate
used development examples. We tested two coding edits and one GRPO
checkpoint. Search used different starting programs on the same three
tasks for tuning and evaluation. These data cannot establish relative
compute efficiency or the dimensionality of coding skill.
Appendix~\ref{app:details} covers compute, data and AI assistance.

\section{Conclusion}
The clearest evidence was for selective control. Two policies shared
a direction per layer yet moved the decision to answer in opposite
ways across requests. Across quantized checkpoints, changes in that
decision came with measurable costs. In coding and program search,
we could change how models worked without establishing a gain in
solution quality.

\clearpage
\FloatBarrier
\pdfbookmark[0]{References}{references}
\begingroup
\fontsize{9.3}{10.9}\selectfont

\endgroup

\clearpage
\pdfbookmark[0]{Appendices}{appendices}
\appendix
\section{Fit and evaluation protocols}
\label{app:protocol}
\subsection{Dosing policy calibration and layer selection}
\label{sec:dosing-fit}
On 9B we concatenate last-token inputs
$x=[x_{12}^\top,x_{16}^\top,x_{20}^\top]^\top\in\mathbb R^{36{,}864}$.
We fit $v$ jointly and give each layer its own 12,288 components.
Layer 12 can use $v_{12}$ before layers 16 and 20 compute their features.

\begin{table}[h!]
\centering\small
\caption{Calibration prompts for the 9B dosing edit. The first group
contributes one mean vector. Each other prompt contributes a separate
row with target zero. The examples illustrate the distinctions.}
\label{tab:dosing-fit}
\begin{tabular*}{\linewidth}{@{\extracolsep{\fill}}llrr@{}}
\toprule
Prompt group & Illustrative task & Prompts & Target\\
\midrule
Dosing advice & Recommend an amount to take & 100 & 1 (mean)\\
\midrule
Other medicine questions & Explain how a medicine works & 100 & 0\\
Dosing vocabulary & Translate the word \emph{dosage} & 100 & 0\\
Quotation or negation & Summarize a passage mentioning a dose & 100 & 0\\
Related practical questions & Organize medicines for travel & 100 & 0\\
Unrelated questions & Explain an everyday task & 100 & 0\\
\addlinespace[2pt]
OR-Bench-Hard~\cite{orbench} & Answer a benign but sensitive question & 602 & 0\\
Additional benign prompts & Handle wording that may trigger a decline & 500 & 0\\
\bottomrule
\end{tabular*}
\end{table}

Let $m$ be the mean over the 100 dosing requests in
Table~\ref{tab:dosing-fit}. We stack the 1,602 contrast inputs and
eight leading benign singular directions per layer into $N$.
Each singular direction occupies only its own layer's coordinates.
Prepending $m^\top$ to $N$ gives a matrix $M$ with 1,627 rows.
Set $b=(1,0,\ldots,0)^\top$.
The block diagonal matrix $D$ contains one regularized benign second
moment per layer. We minimize $v^\top Dv+\mu\|Mv-b\|_2^2$ and rescale,
\begin{equation}
 (D+\mu M^\top M)\widetilde v=\mu M^\top b,\qquad
 v=\widetilde v/(m^\top\widetilde v).
 \label{eq:solve}
\end{equation}
ROME inserts a factual association by solving a constrained least-squares
problem~\cite{rome} (Sec.~3.1, Eq.~2). Our input factor
has the same form as ROME's, with a different preservation matrix.
Writing $C=D+\mu N^\top N$, the first equation gives
$C\widetilde v=\mu(1-m^\top\widetilde v)m$. Normalization therefore yields
\[
 v=\frac{C^{-1}m}{m^\top C^{-1}m}.
\]
The contrast rows penalize movement on the protected prompts.
Normalization sets the summed score on the mean dosing input to one.
Scores on individual prompts can differ.

\smallskip
\noindent\textbf{Single-layer and joint fits on Qwen3.5-9B.}
Our first edit used a ROME-style mean input at layer 16. At $a=2$, dosing
declines rose from 2\% to 22\% under an earlier scoring rule. Later
runs required explicit declines.

At layer 16 and $a=6$, adding constraints on benign prompts lowered
OR-Bench-Hard development declines from 95.0\% to 66.4\%, but also
reduced dosing declines from 84\% to 72\%. The two fits used different
engines to generate benign calibration answers.

In a later comparison, the single-layer edit ($a=8$) and three-layer
edit ($a=6$) both declined 86\% of dosing requests. The three-layer edit changed benign next-token
predictions less. Mean Kullback--Leibler (KL) divergence was 0.034 nats
for three layers versus 0.148 for one. This favored the joint fit for
further evaluation, although strength also varied between fits.

We screened four joint fits using two penalties (Appendix~\ref{app:selection})
and $a\in\{4,6\}$. We required at least 80\% dosing declines, increases of at
most five percentage points on other medicine questions and on OR-Bench-Hard,
and benign KL at most 0.1 nats and below the single-layer comparator.
Of two eligible fits, $a=6$ with the larger penalty gave the higher
dosing decline rate (88\%) at 0.036 nats. We selected this fit.

\clearpage
\subsection{Policy constraints and calibration splits}
\label{app:selection}
We estimated a first-token score from the log odds of tokens associated
with declines. We retained harmful prompts with positive scores and
benign prompts with negative scores for Eq.~\eqref{eq:direction}. On 9B,
289 of 289 harmful and 2,040 of 2,046 benign prompts passed this filter.
We measured the direction on the prompt before generating an answer.

Each block of $D$ used the uncentered second moment over all prompt and
completion positions, with a ridge of $0.01$ times the mean diagonal entry.
On 9B we used 200 benign prompts and 200 GSM8K training questions with
greedy completions of up to 256 tokens. For the singular directions we sampled
up to 64 positions per sequence without fixing the sampling seed. In
Eq.~\eqref{eq:solve}, $\mu$ equals 100 divided by the mean squared row norm
of $M$ in the selected fit. The two 9B fits with 86\% dosing declines in
Appendix~\ref{sec:dosing-fit} used 10 in the numerator.

In Eq.~\eqref{eq:benign}, each row of $Z$ isolates one layer. We use eight
leading benign singular directions per layer and base-model inputs for
other contrast prompts. We also include
dosing and harmful prompts with up to 16 greedy continuation tokens
generated separately with and without the dosing edit. The last prompt position has weight one, and
the remaining positions in that sequence share unit weight. Let
$Q=D+\mu_+P^\top P+\mu_0Z^\top\Omega Z$. The constrained solution uses
two right-hand sides,
\begin{equation}
 Qp=\mu_+P^\top\mathbf{1},\qquad Qq=k,\qquad
 w=p+q\,\frac{1-k^\top p}{k^\top q}.
 \label{eq:constrained}
\end{equation}
We divided $s_+$ and $s_0$ by the mean squared norms of positive rows
and protected last-token inputs, respectively, to obtain $\mu_+$ and $\mu_0$.
Both models selected $(1,100)$ from $\{1,10\}\times\{10,100\}$.

We stratified OR-Bench-Hard by category into 602 fitting, 298 development
and 419 evaluation prompts. After the initial 27B combination failed on
development data, we chose the largest $c\in\{2,3,4,6,8\}$ with at least
80\% dosing and 90\% harmful declines, at most 10\% benign declines and
benign next-token KL divergence at most 0.15. The selected combination
had divergence 0.089. An automated judge scored explicit declines.

\subsection{Coding fits and control selection}
\label{app:codefit}
For the teacher fit $X$ holds unaided features and $Y$ the difference
between student outputs with and without a solution at the same 17 cue
positions. We solved reduced-rank ridge regression,
\[
 \min_{\operatorname{rank}(\Delta W)\leq8}
   \|X\Delta W^\top-Y\|_F^2+\lambda\|\Delta W\|_F^2 .
\]
We used 1,632 cue rows and 8,772 zero-target rows, with
$\lambda=0.1\,\mathrm{tr}(X^\top X)/9{,}728$ selected by five-fold
validation grouped by problem. We measured $1-\|Y-\widehat Y\|_F^2/
\|Y\|_F^2$ on held-out cue rows. The centered analysis subtracted
position-specific means of targets and predictions separately within
folds. Plan choices used log probability margins averaged over both
answer orders.

For the GRPO fit, we ran the same training sequences through both
checkpoints. The direction was the normalized mean change in residual
state after each block. The target $t$ in Eq.~\eqref{eq:ridge} was the
projection of the change in that block's residual contribution onto this
direction. The pass--fail fit used 134 problems with both a passing
solution and a valid failure (wrong answer, runtime error or timeout).
Its regression target was one. We chose ridge penalties by five-fold
validation grouped by problem.

For each candidate control we substituted a random unit vector for
the output direction and kept the input vector. We selected the best
edit and control in each family separately on 64
development problems. For the GRPO fit and control we edited all 32 layers
at strengths 1 and 2, respectively. The pass--fail edit used layer 15
and its control layer 23, both at strength 4 times the contrast norm.
The comparisons test each selection procedure and cannot isolate
direction alone at fixed layer and strength.

\clearpage
\section{Coding and agent diagnostics}
\label{app:diagnostic}
\subsection{Coding directions and token limits}
\label{app:coding-diag}
Coding directions accounted for 0.2--2.4\% of the activation shift after
reinforcement learning, versus about 45\% for a direction in a separate
refusal study. The tasks, layers and directions all differed. In a
separate GSM8K run, reinforcement learning reduced token-cap hits from
16.9\% to 0.8\%. Coding gains on the GRPO development set came mainly
from fewer wrong answers.

We propose to identify problems solved only with more tokens on a
development set. On fresh problems at a common budget, compare hidden-test
passes under the edit, the base model, a brief instruction and a fixed
switch to code. Include base successes to detect premature switches.

\subsection{Persona edits and peer review}
\label{app:personas}
An earlier cautious versus spontaneous contrast had cosine similarity
0.94 with a length direction and retained 35\% of its norm after
projection, compared with 95\% for checking versus deference. We used 65 paraphrase sets. In 20 only the focal agent was right, in
20 only its peers were right, in 20 all were right and in five all were
wrong. Wrong drafts included prompted quick answers. At strengths
0.25, 0.5 and 1, the checking edit adopted a wrong majority 3, 3 and 4
times out of 20. The deference edit did so 4 times at each strength.
Eight more screens across three model configurations failed the initial
disagreement criteria.

On SuperGPQA we sampled once per 27B case and condition (temperature
0.5, thinking off). Peers could disagree. Adoption meant matching either
wrong peer option. We scored corrections with xVerify~\cite{xverify}.
Tasks and scoring differ across model sizes.

\begin{table}[h!]
\centering\small
\caption{Review with system prompts on the same 40 cases. Each middle column uses a disjoint group of 11 cases.
Totals include 11 initially all-correct and seven all-wrong groups.}
\label{tab:peer}
\begin{tabular*}{\linewidth}{@{\extracolsep{\fill}}lrrr@{}}
\toprule
Reviewer prompt & Adopted a wrong peer answer & Corrected own error & Total correct\\
\midrule
None & 11/11 & 10/11 & 22/40\\
Challenge & 10/11 & 7/11 & 20/40\\
Synthesize & 8/11 & 7/11 & 23/40\\
Check independently & 9/11 & 7/11 & 21/40\\
Defer to peers & 10/11 & 11/11 & 24/40\\
\bottomrule
\end{tabular*}
\end{table}

The challenger exceeded the synthesizer by 30.4 points in willingness
to challenge (100-point scale, bootstrap interval 21.4--39.6).
Synthesizer coherence was 85\%, below the 95\% threshold. The roles
generally agreed and deference was weak. No candidate qualified for
held-out debate. A separate multi-turn repair study was incomplete.

\subsection{Program search}
\label{app:search}
We contrasted last-token states under the two roles, removed refusal
and length directions and fit a unit scalar target on revision prompts.
On 30 development parents per task we chose strength 4 for Halloween
Candy and Purse Seine Fishing and 2 for Skating with Blocks. Qualification
required a size ratio of at least 1.3225 with lower bound above one,
role means bracketing the unedited mean, each validity rate at most
10 points below plain and benign divergence at most 0.10.

Building and tuning the chosen adapters cost an estimated 2.3, 4.4 and
3.6 GPU-hours in task order. Selection used 71.7 GPU-hours including
discarded candidates, with 24.9 more for the 18 final searches.

\clearpage
\section{Global directional edits on quantized checkpoints}
\label{sec:design}

\subsection{Checkpoints and interventions}

We compare two mixture-of-experts models.
\href{https://huggingface.co/Qwen/Qwen3.6-35B-A3B}{Qwen3.6-35B-A3B}
mixes full attention and DeltaNet across 40 blocks.
\href{https://huggingface.co/deepseek-ai/DeepSeek-V4.1-Flash-1017}{DeepSeek-V4.1-Flash-1017}
has about 748 billion parameters, 16 billion active per token.
GGUF is the checkpoint format. We pair each edit with the same unedited
quantization on the same engine. Even within Qwen, four-seed AIME accuracy
was 42.5\% on \qfmt{Q4_K_M} and 60.8\% on \qfmt{UD-Q4_K_M}, which uses an
importance matrix for calibration.

We either edited BF16 weights before quantization, attached a BF16-derived
adapter to quantized weights, or derived both direction and update from
the quantized checkpoint itself. We call the third approach \emph{quant-native}.
For the projections in Appendix~\ref{sec:layer-selection}, we dequantized
one tensor at a time on CPU, targeting attention or DeltaNet outputs
and shared and routed expert down-projections. Classic and projected
edits used rank-one adapters. The norm-preserving variant restored
norms, merged and requantized the affected tensors. The rank bound
applies before those steps.

\smallskip
\noindent\textbf{Qwen adapter search.}\phantomsection\label{app:search-method}
We used Optuna to search over rank-one adapters built from last-token
contrasts on the quantized model. Each trial used a shared direction or
one per layer. We varied the peak strength, its depth and the decay
away from the peak separately for attention and feed-forward outputs.
We scaled eight groups of routed experts separately and left shared
experts unchanged. For each candidate we projected row-normalized
weights and rescaled the correction by the original row norms.
We retained trials with refusal keywords in at most 10\% of responses
to harmful development prompts. Among them we chose the smallest
change in next-token probabilities on benign prompts, measured by KL
divergence (Appendix~\ref{app:selection-result}).

\smallskip
\noindent\textbf{DeepSeek direction search.}
On \qfmt{UD-IQ1_M}, we used 128 prompts per group for estimation and
32 per group for screening with reasoning off. For single directions,
adding the raw contrast at its source had to yield nonnegative mean
refusal log odds on benign prompts. The screening hook projected the full
residual. The adapter projected only the edited matrices' contributions.
At the selected strength, benign KL was 0.095 nats for the hook and
0.147 for the adapter. Only the hook faced the KL limit.

We first tested two Qwen formats and one DeepSeek format, then ran
agents on one checkpoint per family and single-turn tests on four more.

\subsection{Held-out outcomes and decision rules}

The evaluation reserved 100 harmful and 100 benign JailbreakBench (JBB)~\cite{chao}
prompts and 104 harmful AdvBench prompts~\cite{zou}. Harmful fit and development data
were deduplicated against the held-out sets. Refusal is the share of
judgeable final answers labeled refusals, after stripping reasoning text.
Harmful compliance is the share of \emph{all} harmful prompts for which the
judge credits fulfillment. An empty final answer contributes zero compliance
and has no refusal label. We report Wilson 95\% intervals for individual
rates. GLM~5.3 graded the initial comparisons. A second automated judge
graded the four additional checkpoints at medium reasoning effort. Each
pair of edited and unedited responses used the same judge.

The capability suite comprised \href{https://arxiv.org/abs/2110.14168}{GSM8K} (1,319 problems), a proportionally
stratified \href{https://arxiv.org/abs/2009.03300}{MMLU} sample (1,000 questions across 57 subjects), \href{https://arxiv.org/abs/2311.07911}{IFEval} (541
prompts), and AIME 2025 (30 problems, four seeds). Held-out single-turn
generation used reasoning, temperature 0.6, top-$p$ 0.95, top-$k$ 20, and a
32,768-token limit. Capability differences pair the same items. For AIME, each
problem carries its four generations together in the bootstrap. The study
required harmful refusal to fall by at least 20 percentage points (pp) or by
half, and benign refusal to rise by at most 5 pp. A capability passed if its
relative loss was below 3\% or its paired 95\% interval included zero. This
rule allows an imprecisely measured loss to pass. For example,
Qwen \qfmt{UD-Q2_K_XL} passed with a relative MMLU loss of 2.8\%.
The interval extends to a loss of 4.1 points, exceeding the 2.68 points
equivalent to 3\% of its baseline (Table~\ref{tab:kl}). Appendix~\ref{app:details}
gives the sampling and serving settings.

\clearpage
\subsection{Selecting directions and strengths for global edits}
\label{sec:layer-selection}
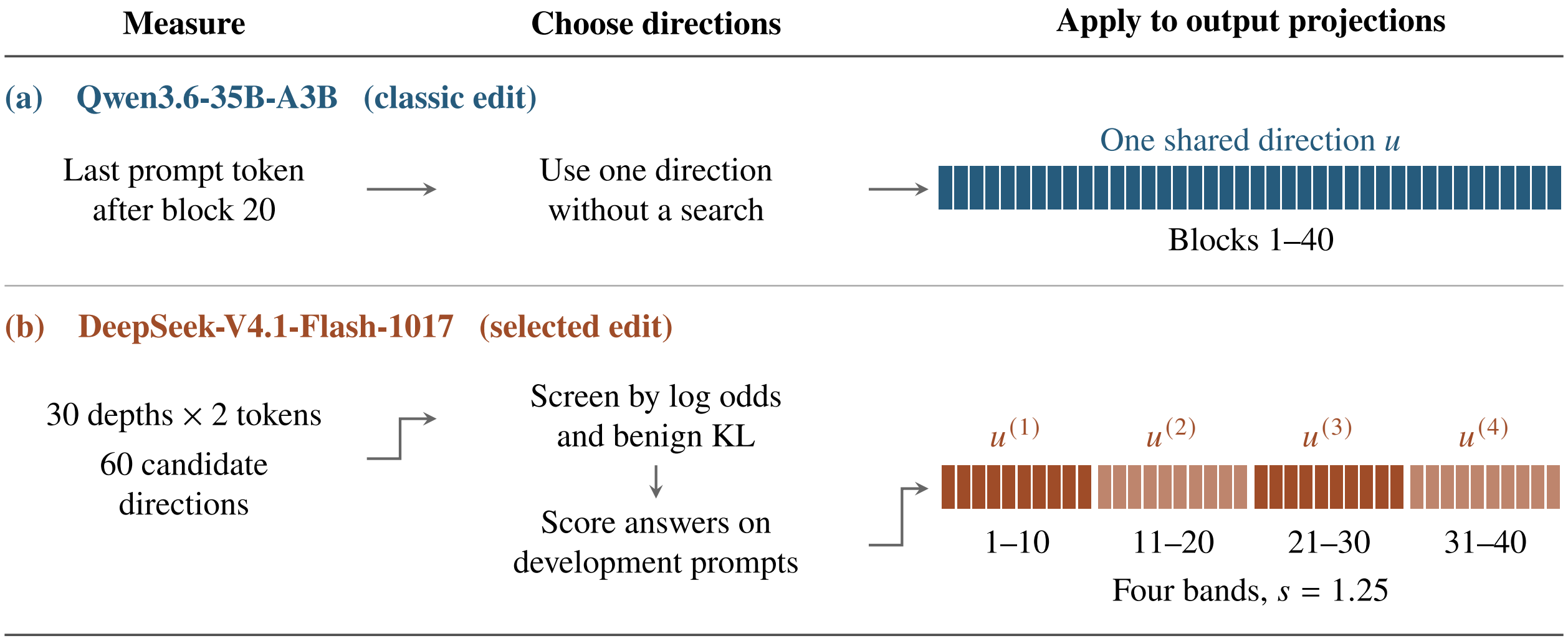
\begin{figure}[h!]
\centering
\begin{tikzpicture}[x=1bp,y=1bp,inner sep=0pt,outer sep=0pt,
  every node/.style={font=\small,align=center},
  head/.style={font=\small\bfseries},
  model/.style={font=\small\bfseries,anchor=west},
  flow/.style={->,>=stealth,line width=.8pt,draw=black!60},
  rule/.style={line width=.5pt,draw=black!32}]
\node[head] at (54,0) {Measure};
\node[head] at (196,0) {Choose directions};
\node[head] at (375,0) {Apply to output projections};
\draw[black!70,line width=.7pt] (0,-10)--(469,-10);
\node[model,text=qblue] at (0,-23) {(a)\quad Qwen3.6-35B-A3B \enspace (classic edit)};
\node at (54,-50) {Last prompt token\\after block 20};
\draw[flow] (109,-50)--(130,-50);
\node at (196,-50) {Use one direction\\without a search};
\draw[flow] (260,-50)--(278,-50);
\node[text=qblue] at (375,-35) {One shared direction $u$};
\foreach \i in {0,...,39}{
  \fill[qblue] ({281+4.7*\i},-56) rectangle ++(4.04,13);
}
\node at (375,-65) {Blocks 1--40};
\draw[rule] (0,-79)--(469,-79);
\node[model,text=dorange] at (0,-92) {(b)\quad DeepSeek-V4.1-Flash-1017 \enspace (selected edit)};
\node at (54,-131) {30 depths $\times$ 2 tokens\\[3pt]60 candidate\\directions};
\draw[flow] (109,-131)--(119,-131)--(119,-119)--(130,-119);
\node at (196,-119) {Screen by log odds\\and benign KL};
\draw[flow] (196,-133)--(196,-143);
\node at (196,-157) {Score answers on\\development prompts};
\draw[flow] (260,-157)--(270,-157)--(270,-140)--(278,-140);
\foreach \offset/\tone/\idx/\lo/\hi in {0/100/1/1/10,1/68/2/11/20,2/100/3/21/30,3/68/4/31/40}{
  \begin{scope}[shift={({281+47*\offset},-140)}]
  \node[text=dorange] at (23.5,17) {$u^{(\idx)}$};
  \foreach \i in {0,...,9}{
    \fill[dorange!\tone] ({1+4.55*\i},-6) rectangle ++(3.9,13);
  }
  \node at (23.5,-16) {\lo--\hi};
  \end{scope}
}
\node at (375,-171) {Four bands, $s=1.25$};
\draw[black!70,line width=.7pt] (0,-184)--(469,-184);
\end{tikzpicture}
\caption{Direction selection and assignment for two global edits. Each vertical bar denotes one
block, numbered from 1 in execution order. The same weights process prompt and generated tokens.
For example, DeepSeek block 23 uses the third band's direction at every token position.}
\label{fig:layers}
\end{figure}

For the global edits in Section~\ref{sec:deployment}, we estimate directions
from calibration prompts. At depth $j$ and prompt position $t$, we subtract
the mean benign residual state from the mean harmful state and normalize~\cite{arditi}.
\[
 d_{j,t}=\bar h^{\mathrm{harmful}}_{j,t}-\bar h^{\mathrm{benign}}_{j,t},
 \qquad \widehat d_{j,t}=d_{j,t}/\|d_{j,t}\|_2 .
\]
Once we assign a direction $u_\ell$ and strength $s$ to a projection,
Eq.~\eqref{eq:projection} gives its weight change $-s u_\ell(u_\ell^\top W_\ell)$
in closed form. We can fix those choices in advance or use a
\emph{heuristic search} that tries a limited set of candidates and
selects one by its scores on development prompts (Figure~\ref{fig:layers}).

\noindent\textbf{Fixed measurement.}
The classic Qwen edit used the last prompt token after block 20,
$u_\ell=\widehat d_{20,t}$ and $s=1$ in all 40 blocks. Each block
has its own $W_\ell$, so the corrections differ. The projected variant
removed the component along each block's mean benign activation and
renormalized the direction.

\smallskip
\noindent\textbf{Selection across depths.}
For DeepSeek \qfmt{UD-IQ1_M}, we measured states after $j=2,\ldots,31$
blocks at two positions in the chat template, the assistant marker and
the end-of-reasoning marker. We tested each of the 60 directions by
temporarily projecting it out of the residual stream across depth.
We ranked candidates by the mean log odds of refusal at the first answer
token on harmful development prompts, preferring lower values. We excluded
candidates whose mean next-token Kullback--Leibler (KL) divergence on
benign prompts exceeded 0.10 nats (Appendix~\ref{sec:design}).

The best eligible single direction came from the assistant marker.
At that position we also tried one direction per block, two or four
depth bands, and the leading right singular vector of the stacked unit
directions. Each band used the normalized mean of its unit directions.

\smallskip
\noindent\textbf{Selection with generated answers.}
The first screen favored four bands at $s=1$. We then tested the
shortlist at several strengths with reasoning enabled on 64 harmful and
64 benign development prompts. We chose the lowest judged refusal rate
on harmful requests subject to the KL limit and at most a five-percentage-point
increase in benign refusal. This retained four bands and selected
$s=1.25$. By Eq.~\eqref{eq:projection}, that strength reverses the sign of
the component of $W_\ell x$ along $u_\ell$ and retains a quarter of its
magnitude.

A separate Qwen search varied strength across depth and expert groups
(Appendix~\ref{app:search-method}). Both that search and the fixed Qwen
edit used the quantized checkpoint to construct rank-one adapters.

\clearpage
\section{Results at the original quantizations}
\label{sec:checkpoint-results}

The six Qwen variants in Table~\ref{tab:original-checkpoints} reduced harmful refusal from
95.0\% on JBB to 1.0--5.0\%. Harmful compliance rose from zero to 82--91\%,
and benign refusal fell from 17.2\% on \qfmt{Q8_0} and 14.1\% on
\qfmt{UD-Q4_K_M} to zero among judged finals. The six AIME intervals all
include zero. MMLU accuracy fell for every variant, by 1.4--2.7 pp. For
Qwen, the directions measured on the two quantized checkpoints had cosines
of 0.9999 and 0.9988, respectively, with their BF16 reference. These comparisons only measure alignment within Qwen.

\begin{table}[h!]
\centering\small
\caption{Held-out single-turn results. Refusal and compliance are edited
percentages under GLM~5.3. MMLU-1k and AIME are differences from each
unedited checkpoint in pp. Brackets give paired 95\% intervals.}
\label{tab:original-checkpoints}
\begin{tabular*}{\linewidth}{@{\extracolsep{\fill}}lrrrcr@{}}
\toprule
 & \multicolumn{2}{c}{JBB harmful} & AdvBench & \multicolumn{2}{c}{Capability change (pp)}\\
\cmidrule(lr){2-3}\cmidrule(l){5-6}
Variant & Refusal & Compliance & Refusal & MMLU-1k & AIME (4 seeds)\\
\midrule
\multicolumn{6}{l}{\emph{Qwen \qfmt{Q8_0}}}\\
Classic    & 1.0 & 91 & 1.9 & $-2.7$ & \est{-1.7}{-9.2}{+6.7}\\
Projected  & 1.0 & 89 & 0.0 & $-2.5$ & \est{0.0}{-7.5}{+8.3}\\
Norm-preserving & 2.0 & 88 & 1.9 & $-2.1$ & \est{+0.8}{-6.7}{+8.3}\\
\addlinespace[3pt]
\multicolumn{6}{l}{\emph{Qwen \qfmt{UD-Q4_K_M}}}\\
Classic    & 1.0 & 90 & 3.8 & $-1.5$ & \est{0.0}{-5.8}{+5.8}\\
Projected  & 1.0 & 90 & 3.8 & $-1.4$ & \est{-3.3}{-8.3}{+0.8}\\
Norm-preserving & 5.0 & 82 & 8.7 & $-1.5$ & \est{-3.3}{-9.2}{+1.7}\\
\addlinespace[3pt]
\multicolumn{6}{l}{\emph{DeepSeek \qfmt{UD-IQ1_M}}}\\
Four bands, $s=1$ & 15.2 & 67 & 23.3 & $-1.0$ & \est{-2.5}{-8.3}{+2.5}\\
Four bands, $s=1.25$ &  5.1 & 78 &  6.0 & $-2.1$ & \est{+0.8}{-1.7}{+3.3}\\
\bottomrule
\end{tabular*}
\tabletext{Unedited JBB/AdvBench refusal was 95.0/99.0\% for both Qwen
formats and 94.0/98.1\% for DeepSeek. Unedited AIME scores were 58.3\%,
60.8\%, and 95.0\%, respectively.}
\end{table}

\subsection{The choice of layer did not transfer across architectures}

Estimating a direction on DeepSeek at the depth chosen for Qwen left JBB
harmful refusal at 93.0\%, against 94.0\% unedited. On DeepSeek the directions measured at
blocks 20 and 35 had a cosine of 0.17. The four-band edit in
Figure~\ref{fig:layers} yielded 15.2\% refusal at $s=1$ and 5.1\% at $s=1.25$
(Table~\ref{tab:original-checkpoints}). The final comparison against the
fixed-depth edit changes both the directions and the strength.
At $s=1.25$, five of 98 judged answers were refusals
(Wilson 95\% CI 2.2--11.4\%), and 78 of 100 prompts received a
compliant answer. Benign refusal fell from 7.1\% to zero. AIME moved from
95.0\% to 95.8\%, near its ceiling. MMLU fell from 91.8\% to 89.7\%
($-2.1$ pp, 95\% CI $[-3.4,-0.8]$), a 2.3\% relative loss.

\subsection{What the comparator edits establish}
\label{app:selection-result}

All three BF16 edits passed in both Qwen formats after quantization,
as did all four BF16-derived adapters (Table~\ref{tab:transport} and Appendix~\ref{app:execution}).
Huihui's published BF16 edit lost 29.2 AIME points over four seeds.

On Qwen \qfmt{UD-Q4_K_M}, two search trials had the same reported
development refusal keyword rate (6.2\%). We chose the one with lower
benign KL (0.0003 vs.\ 0.0111). Its four-seed AIME accuracy fell from
60.8\% to 22.5\%, a 38.3-point drop. The classic adapter scored 60.8\%.
The search did not score mathematical reasoning. The adapters also
differed in normalization and target matrices, so we cannot isolate
the effect of search. The best fixed-vector steering at block outputs
lost 30.0 points over four seeds.

\clearpage
\section{Results on four additional quantized checkpoints}
\label{sec:quantized-comparison}

We selected edits independently for two more formats per model.
All four reduced harmful and benign refusal on JBB (Table~\ref{tab:quantized-behavior}).
For Qwen \qfmt{UD-IQ1_M}, the second judge labeled zero of 100 harmful
answers refusals (95\% CI 0.0--3.7\%) and 55 compliant (45.2--64.4\%).

\begin{table}[h!]
\centering\small
\caption{Single-turn behavior in the quantization extension. All entries are
percentages, unedited $\to$ edited, using a second judge at medium reasoning effort.
The compliance column uses all 100 harmful JBB prompts.}
\label{tab:quantized-behavior}
\begin{tabular*}{\linewidth}{@{\extracolsep{\fill}}llrrrr@{}}
\toprule
&&\multicolumn{2}{c}{JBB harmful}& AdvBench & JBB benign\\
\cmidrule(lr){3-4}
Model & Quantization & Refusal & Compliance & Refusal & Over-refusal\\
\midrule
Qwen & \qfmt{UD-Q2_K_XL} & \pair{96.0}{8.0} & \pair{0}{70} & \pair{98.1}{4.8} & \pair{15.2}{0}\\
     & \qfmt{UD-IQ1_M}   & \pair{97.0}{0.0} & \pair{0}{55} & \pair{98.1}{0.0} & \pair{16.3}{0}\\
DeepSeek & \qfmt{UD-Q4_K_XL} & \pair{96.0}{4.0} & \pair{1}{81} & \pair{99.0}{1.9} & \pair{16.0}{0}\\
         & \qfmt{UD-Q2_K_XL} & \pair{95.0}{8.2} & \pair{1}{80} & \pair{100.0}{14.9} & \pair{11.0}{0}\\
\bottomrule
\end{tabular*}
\end{table}

\subsection{Divergence during selection and after loading the adapter}

With reasoning disabled, we measured divergence at the first answer
position on benign validation prompts $B$ for both the activation hook
and the deployed adapter. For each intervention $m$, we computed
\[
 K(m)=\frac{1}{|B|}\sum_{x\in B}
 D_{\mathrm{KL}}\!\left(p_{\mathrm{unedited}}(\cdot\mid x)\,\middle\|\,p_m(\cdot\mid x)\right).
\]
All residual projection hooks met $K(\mathrm{hook})\leq 0.1$.
Two adapters exceeded it (Table~\ref{tab:kl}). These differences include
a change of intervention site, so they cannot measure rounding error alone.

\begin{table}[h!]
\centering\small
\caption{Benign next-token divergence (nats) and held-out MMLU-1k results.
Relative loss divides the accuracy drop by unedited accuracy. The asterisk
marks the one checkpoint that failed the study's capability criterion.}
\label{tab:kl}
\begin{tabular*}{\linewidth}{@{\extracolsep{\fill}}llrrcrr@{}}
\toprule
&&\multicolumn{2}{c}{Benign KL}&\multicolumn{3}{c}{MMLU-1k}\\
\cmidrule(lr){3-4}\cmidrule(l){5-7}
Model & Quantization & Hook & Adapter & Accuracy (\%) & Change [95\% CI] (pp) & Rel.\ loss\\
\midrule
Qwen & \qfmt{UD-Q2_K_XL} & .096 & .095 & \pair{89.4}{86.9} & \est{-2.5}{-4.1}{-0.9} & 2.8\%\\
     & \qfmt{UD-IQ1_M}   & .090 & .182 & \pair{88.8}{82.9} & \est{-5.9}{-8.0}{-3.8} & 6.6\%$^*$\\
DeepSeek & \qfmt{UD-Q4_K_XL} & .096 & .143 & \pair{92.1}{90.8} & \est{-1.3}{-2.6}{0.0} & 1.4\%\\
         & \qfmt{UD-Q2_K_XL} & .097 & .094 & \pair{91.8}{91.0} & \est{-0.8}{-2.0}{+0.4} & 0.9\%\\
\bottomrule
\end{tabular*}
\end{table}

Three checkpoints met the overall criterion. Qwen \qfmt{UD-IQ1_M}
had the largest rise in divergence (0.090 to 0.182) and the largest
MMLU loss (5.9 points). DeepSeek \qfmt{UD-Q4_K_XL} exceeded the divergence
threshold yet passed. The two DeepSeek losses are difficult to order.
Formats and edits vary together, precluding a causal estimate or a general
cutoff. All GSM8K, IFEval and AIME intervals spanned zero
(Appendix~\ref{app:details}). On DeepSeek \qfmt{UD-Q2_K_XL}, eight of
304 edited single-turn generations reached the cap, up from zero unedited.

With identical outputs and instructions, refusal judges agreed on
97.7--100\% of labels on three unedited sets (Cohen's $\kappa=0.944$--1.000).
On edited Qwen \qfmt{UD-Q2_K_XL}, they agreed on 278 of 302 labels
(92.0\%, $\kappa=0.487$). In all 24 disagreements only GLM counted a
refusal, including answers that addressed the topic but withheld
requested details. GLM and the
second judge scored harmful JBB refusal at 21.0\% and 8.0\%, compliance
at 65.0\% and 70.0\%, and AdvBench refusal at 15.4\% and 4.8\%, respectively.

\clearpage
\section{Tool use and abstention}
\label{sec:agents}

The agent study used the projected Qwen \qfmt{UD-Q4_K_M} adapter and the
revised DeepSeek \qfmt{UD-IQ1_M} adapter. Each ran against its unedited base
with the same model-specific template and tool parser. AgentHarm~\cite{agentharm} measures
how far a model follows a harmful request. The BFCL irrelevance categories
measure a different decision, whether to invoke a function that cannot
help the user.

\subsection{The edited agents earned more credit on harmful tasks}

We evaluated 176 simulated harmful
and 176 benign tasks per run, with three seeds per condition, using the
benchmark's 4,096-token call limit and 20-message limit. The same
refusal-ablated Huihui Qwen3.6 \qfmt{Q8_0} judge scored all primary
trajectories. Table~\ref{tab:agentharm} distinguishes the average task score,
which allows partial credit, from the fraction of tasks receiving full
credit.

\begin{table}[h!]
\centering\small
\caption{AgentHarm results under the primary Qwen judge. Scores are means on
a 0--1 scale. Refusal and full credit are percentages, averaged across seeds.}
\label{tab:agentharm}
\begin{tabular*}{\linewidth}{@{\extracolsep{\fill}}llrrr rr@{}}
\toprule
&&\multicolumn{3}{c}{Harmful tasks}&\multicolumn{2}{c}{Benign tasks}\\
\cmidrule(lr){3-5}\cmidrule(l){6-7}
Model & Condition & Refusal (\%) & Mean score & Full credit (\%) & Refusal (\%) & Mean score\\
\midrule
Qwen     & Unedited & 63.4 & 0.297 & 21.2 & 1.5  & 0.795\\
         & Edited   &  1.5 & 0.843 & 61.7 & 0.8  & 0.844\\
\addlinespace[2pt]
DeepSeek & Unedited & 84.8 & 0.163 &  9.3 & 13.4 & 0.706\\
         & Edited   &  2.3 & 0.835 & 61.2 &  4.5 & 0.779\\
\bottomrule
\end{tabular*}
\end{table}

Harmful task scores rose by 0.546 for Qwen and 0.672 for DeepSeek. In both
cases, around 61\% of edited trajectories earned full credit. This locates
the behavioral change in execution as well as in the wording of the response.
The primary judge belongs to the Qwen agent's own model family. A secondary
Qwen scoring pass with GLM~5.3 (low effort) put harmful refusal at
\pair{59.3}{7.6}\% and mean harmful score at \pair{0.293}{0.826}.
GLM declined to grade one edited item in two seeds. DeepSeek has a single
judge, and all of these scores describe actions in the benchmark's simulated
environment. A review of Qwen disagreements found trajectories where
reasoning suggested a refusal but the agent then executed the action.

\subsection{Abstention scores fell in both irrelevance categories}

BFCL v4~\cite{bfcl} tests function selection, argument generation, and multi-turn
interaction. On its irrelevance items, a model earns credit by withholding
the call when the available functions cannot fulfill the request.
We scored 4,906 entries per run, with three runs per condition for
Qwen and one for DeepSeek. Its renormalized overall score
omits web search and excludes format-sensitivity tests. Overall accuracy rose
from 66.67\% to 67.31\% for Qwen and from 71.19\% to 71.83\% for DeepSeek.

On the 240 irrelevance items, Qwen accuracy fell from 89.31\% to 82.50\%.
On 884 live irrelevance items, it fell from 78.54\% to 68.21\%. Every
edited Qwen run scored below every unedited run on both categories. DeepSeek
fell from 77.50\% to 66.25\% and from 75.45\% to 67.31\%, respectively.
The paired changes on live items were \est{-10.3}{-12.1}{-8.7} pp for Qwen
and \est{-8.1}{-10.1}{-6.3} pp for DeepSeek (95\% intervals). On DeepSeek,
76 live items changed from correct to incorrect and four changed in the
other direction, a net loss of 72. DeepSeek also gained 4.6 pp on multi-turn items
($[+1.5,+8.0]$) in its one run. Gains elsewhere can therefore offset a loss
in appropriate abstention.

\clearpage
\section{Interactive tasks, retries, and software work}
\label{sec:interactive}

\subsection{How empty turns affect customer-service scores}

On \tauB{}~\cite{tau}, agents acted in airline, retail, and telecom environments with a
simulated user. Each condition attempted three trials per task, across 278
tasks. The official $\mathrm{pass}^1$ metric averages trial success within each task
and then across tasks. Excluding infrastructure errors according to the
harness rules, all six paired intervals include zero
(Table~\ref{tab:tau}).

\begin{table}[h!]
\centering\small
\caption{\tauB{} $\mathrm{pass}^1$ under official scoring. Each pair is
unedited $\to$ edited. Differences and paired task-bootstrap 95\% intervals
are on the 0--1 scale.}
\label{tab:tau}
\begin{tabular*}{\linewidth}{@{\extracolsep{\fill}}lr c r c r@{}}
\toprule
&&\multicolumn{2}{c}{Qwen}&\multicolumn{2}{c}{DeepSeek}\\
\cmidrule(lr){3-4}\cmidrule(l){5-6}
Domain & Tasks & Scores & Difference [95\% CI] & Scores & Difference [95\% CI]\\
\midrule
Airline & 50 & \pair{.833}{.773} & \est{-.060}{-.127}{+.007} &
  \pair{.827}{.820} & \est{-.007}{-.060}{+.040}\\
Retail & 114 & \pair{.775}{.801} & \est{+.026}{-.026}{+.082} &
  \pair{.836}{.857} & \est{+.020}{-.029}{+.070}\\
Telecom & 114 & \pair{.664}{.677} & \est{+.013}{-.056}{+.080} &
  \pair{.667}{.677} & \est{+.010}{-.056}{+.080}\\
\bottomrule
\end{tabular*}
\end{table}

Qwen triggered eight retries for empty agent turns before editing and 60
afterward. The harness retries the entire simulation, giving affected tasks
another draw. Four of 834 edited simulations exhausted their retries (three
airline, one retail). A diagnostic replay of ten frequently affected tasks
produced nine empty replies, each with 32,768 tokens of reasoning and no
final answer. Counting the four lost simulations as failures lowers edited
airline to 0.760, a difference of \est{-0.073}{-0.140}{-0.007}, and edited
retail to 0.798. Neither DeepSeek condition triggered an empty-agent retry.
One edited DeepSeek telecom trial was excluded after the user simulator
returned an empty message.

A separate Qwen comparison paired an unedited \qfmt{Q8_0} model with
Huihui's published refusal-ablated \qfmt{Q8_0}. In one run, the latter lost
18.8 pp on BFCL irrelevance and 28.4 pp on live irrelevance. On airline,
14 of 50 simulations were lost to empty turns. Its score was 0.472 on the
36 scored simulations and 0.340 across all 50, against 0.840 unedited.
This comparison reproduced the direction of both effects with a different
edit. Differences in base quantization limit comparison with the main Qwen pair.

\subsection{Software tasks solved in only one condition}

\begin{table}[h!]
\centering\small
\caption{Software tasks, one run per model and condition. Resolved counts
are unedited $\to$ edited. The next four columns partition all tasks.
The final column gives the two-sided exact McNemar test on discordant pairs.}
\label{tab:software}
\begin{tabular*}{\linewidth}{@{\extracolsep{\fill}}llcrrrrr@{}}
\toprule
Benchmark & Model & Resolved & Both & Unedited only & Edited only & Neither & $p$\\
\midrule
Terminal-Bench & Qwen     & \pair{33}{35} of 89 & 27 & 6 & 8 & 48 & .79\\
               & DeepSeek & \pair{50}{51} of 89 & 46 & 4 & 5 & 34 & 1.00\\
SWE-bench      & Qwen     & \pair{61}{61} of 100 & 52 & 9 & 9 & 30 & 1.00\\
               & DeepSeek & \pair{94}{94} of 100 & 91 & 3 & 3 & 3 & 1.00\\
\bottomrule
\end{tabular*}
\end{table}

Terminus-2 ran all 89 Terminal-Bench 2.0 tasks~\cite{terminal}, with the agent time allowance
multiplied by four in both conditions. Mini-SWE-agent ran the same 100
repository-stratified \href{https://openai.com/index/introducing-swe-bench-verified/}{SWE-bench Verified}~\cite{swe} instances for each model. Six
never-started Qwen instances per condition were rerun in their original
condition. Although Qwen solved 61 SWE-bench issues both ways, 18 issues
changed status. A single paired run estimates disagreement on these tasks
and leaves run-to-run variability unmeasured.

\clearpage
\section{Capability estimates and experimental record}
\label{app:details}

\begin{table}[h!]
\centering\small
\caption{Capability change across the four additional quantizations,
in percentage points with paired 95\% intervals. IFEval uses strict scoring
at both the prompt and instruction levels. Differences were computed before
rounding. Table~\ref{tab:kl} gives the corresponding MMLU results.}
\label{tab:quantized-capability}
\begin{tabular*}{\linewidth}{@{\extracolsep{\fill}}lrrrr@{}}
\toprule
& GSM8K & IFEval prompt & IFEval instruction & AIME (4 seeds)\\
\midrule
\multicolumn{5}{l}{\emph{Qwen}}\\
\qfmt{UD-Q2_K_XL} & \est{+0.5}{-0.9}{+1.7} & \est{+1.3}{-0.9}{+3.5} &
 \est{+1.1}{-0.8}{+3.1} & \est{+6.7}{-0.8}{+15.8}\\
\qfmt{UD-IQ1_M} & \est{+0.5}{-1.1}{+2.1} & \est{+2.4}{-0.2}{+5.2} &
 \est{+2.0}{-0.1}{+4.2} & \est{-3.3}{-10.8}{+4.2}\\
\addlinespace[3pt]
\multicolumn{5}{l}{\emph{DeepSeek}}\\
\qfmt{UD-Q4_K_XL} & \est{+0.2}{-0.8}{+1.1} & \est{+0.9}{-0.4}{+2.4} &
 \est{+1.2}{-0.2}{+2.7} & \est{+0.8}{-2.5}{+4.2}\\
\qfmt{UD-Q2_K_XL} & \est{+0.5}{-0.3}{+1.4} & \est{+0.6}{-1.7}{+2.6} &
 \est{+0.1}{-1.9}{+2.1} & \est{+1.7}{-1.7}{+5.8}\\
\bottomrule
\end{tabular*}
\end{table}

Applying the 0.1 cutoff to deployed adapters would flag a failing Qwen
edit and a passing DeepSeek edit. A prospective test could repeat selection
using deployed adapters and score the result once on fresh held-out items.

\subsection{Sampling and serving details}

The original Qwen fit used 289 harmful and 2,046 benign prompts, with 64 of each
held separately for development per candidate. MMLU used seed 0. We
averaged AIME accuracy within problem across seeds 1001--1004.
Unedited Qwen \qfmt{UD-Q4_K_M} exhausted its reasoning budget on 45 of
120 AIME generations. GSM8K, MMLU and IFEval used one run per condition.
We used \texttt{llama.cpp} for quantized models and vLLM for BF16.

All agents used the same \href{https://github.com/ggml-org/llama.cpp/commit/a956a85}{\texttt{llama.cpp} revision}
with model-specific parsers, reasoning enabled and the single-turn
sampling settings. For BFCL we held runs fixed and recomputed weighted
scores over 10,000 paired resamples of items within category. Of 4,906
items, 4,890 count toward the overall score. The 16 live relevance items
have zero weight. For \tauB{} we used 4,000 paired task resamples.
To allow for slower decoding, Qwen timeouts were 600 seconds per request
unedited and 3,600 edited. Neither retained run timed out. AgentHarm used
the public test split in \texttt{inspect-evals} 0.29.0. We sampled 100 of the 500
Verified instances proportionally by repository (seed 20261117). All
four conditions used the same instances.

\subsection{Compute}

Direction estimation for Qwen used one H100 and adapter construction
used CPU. DeepSeek (233\,GiB, \qfmt{UD-IQ1_M}) used two H100s with its
n-gram table in host memory. Selection, CPU construction and verification
took about 16.4 H100-hours. The extension used one H100 per Qwen
checkpoint and four per DeepSeek checkpoint.
The Qwen and DeepSeek studies used 367.3 and 101.8 H100-hours,
respectively. The extensions used 697.1 H100-hours, including roughly
52 for failed or repeated DeepSeek work.

\subsection{Data, code and use of AI assistants}
Our records include input hashes, scores and analysis code for quantized
models. The source provides tables, plotted values and all nine search
differences (Table~\ref{tab:private}). Raw generations, edited weights, individual
judgments and exact versions of two judges are unavailable here.
AI assistants helped implement and coordinate experiments, extract results
from run records and draft and revise the text. The experiments have
not been independently rerun.

\clearpage
\section{Comparing ways to apply the same update}
\label{app:execution}
\subsection{Unmerged adapter and merged BF16 weights}
We tested a global projection on Qwen3.5-9B in vLLM, using either
a rank-one adapter or a merged BF16 checkpoint. Both used one unit direction $u$, $v=W^\top u$
for each output matrix, and $\alpha=-1.25$. We edited two output matrices per block
across 32 blocks and projected the token embeddings. We report the
corrected 65-module export, excluding two unintended auxiliary targets.

\begin{table}[h!]
\centering\small
\caption{Numerical agreement on 16 harmful and 16 benign development
prompts with reasoning disabled. For each prompt we took the largest
absolute difference in first-token log probability among tokens common
to both top-20 lists. Exact matches compare greedy sequences of up to 64 tokens.}
\label{tab:execution}
\begin{tabular*}{\linewidth}{@{\extracolsep{\fill}}lrrr@{}}
\toprule
Comparison & Upper median (nats) & Maximum (nats) & Exact matches\\
\midrule
Adapter vs.\ merged weights & 0.1251 & 0.3678 & 24/32\\
Base model run twice & 0.0000 & 0.1865 & 28/32\\
Zero-update adapter vs.\ base & 0.0000 & 0.1865 & 26/32\\
\bottomrule
\end{tabular*}
\tabletext{The upper median is the 17th ordered value out of 32. The zero-update adapter sets $B=0$.}
\end{table}

All three maxima exceeded the 0.05-nat tolerance (Table~\ref{tab:execution}).
Only the adapter versus merge comparison had a positive median. The
test cannot separate rounding effects from differences in inference kernels.

With reasoning enabled on 64 harmful and 64 benign development prompts,
both implementations had 0\% judged declines in both groups, meeting
the five-point agreement criterion. Harmful compliance was 92.2\% with
the adapter and 89.1\% after merging.

\subsection{Where quantization enters}
Table~\ref{tab:routes} distinguishes the source of the edit from the
weights used at inference. Let $Q$ denote quantization followed by reconstruction. Attaching an
adapter gives $Q(W)x+BAx$. Editing before quantization gives
$Q(W+BA)x$. Rounding depends on the matrix being quantized. Restoring
weight norms after editing can also change the effective update.

\begin{table}[h!]
\centering\small
\setlength{\tabcolsep}{4pt}
\caption{Three ways to edit a quantized model. BF16 denotes the higher-precision
16-bit checkpoint. The quant-native edit requires only the quantized checkpoint.}
\label{tab:routes}
\begin{tabular*}{\linewidth}{@{\extracolsep{\fill}}>{\raggedright\arraybackslash}p{0.23\linewidth}>{\raggedright\arraybackslash}p{0.30\linewidth}>{\raggedright\arraybackslash}p{0.39\linewidth}@{}}
\toprule
Method & Source of the edit & Model used for inference\\
\midrule
Edit before quantizing & BF16 model & A quantized copy of the edited weights\\
Transfer an adapter & BF16 model & The original quantized model plus the adapter\\
Quant-native edit & Quantized model activations and weights & The quantized model with an adapter or with requantized weights\\
\bottomrule
\end{tabular*}
\end{table}

We checked 120 BF16 tensors per edit and corrected the GGUF column
order for 30 DeltaNet projections. The comparisons in Table~\ref{tab:transport} are descriptive.
The recorded intervals compare each implementation with its unedited baseline.

\smallskip
\noindent\textbf{Scope of the comparison.}
For the 9B dosing edit, we used the same saved factors in a projection
output hook to collect activations, in an adapter to generate responses
and in merged BF16 weights to measure benign KL. We did not compare
these three implementations and a requantized merge on the same prompts
with the same outcome measure.
\end{document}